\documentclass[10pt,twocolumn,letterpaper]{article}

\usepackage[pagenumbers]{cvpr}

\usepackage{amsmath,amsfonts,bm}

\def\eqref#1{equation~\ref{#1}}

\def\1{\bm{1}}

\DeclareMathAlphabet{\mathsfit}{\encodingdefault}{\sfdefault}{m}{sl}
\SetMathAlphabet{\mathsfit}{bold}{\encodingdefault}{\sfdefault}{bx}{n}

\definecolor{cvprblue}{rgb}{0.21,0.49,0.74}
\usepackage[pagebackref,breaklinks,colorlinks,allcolors=cvprblue]{hyperref}
\usepackage{url}
\usepackage{microtype}
\usepackage{url}
\usepackage{caption}
\usepackage{latexsym}
\usepackage{amsmath}
\usepackage{booktabs}
\usepackage[capitalize]{cleveref}
\usepackage{adjustbox}
\usepackage{makecell}
\usepackage[table]{xcolor}
\usepackage{arydshln}
\usepackage[most]{tcolorbox}
\usepackage{titletoc}
\titlecontents{section}
  [2.5em]
  {\bfseries}
  {\contentslabel{2.5em}}
  {}
  {\titlerule*[0.5em]{.}\contentspage}
\usepackage{wrapfig}
\usepackage{algorithm}
\usepackage{aliascnt}

\usepackage{algorithmicx}
\usepackage{algpseudocode}
\usepackage{lineno}
\usepackage{xspace}
\newcommand{\methodname}{VLVLM\xspace}
\newcommand{\Sref}[1]{\S\ref{#1}}
\def\confName{CVPR}
\def\confYear{2027}
\title{Learning Variable Length Visual Tokens for Efficient Vision Language Models}
\author{
\textbf{Yusen Peng}$^{1}$,\;
\textbf{Valentin Hofmann}$^{2}$,\;
\textbf{Yuki M Asano}$^{3}$,\;
\textbf{Sachin Kumar}$^{1}$ \\[2pt]
$^{1}$The Ohio State University \quad $^{2}$Ludwig-Maximilians-Universität München \\ $^{3}$University of Technology Nuremberg \\[2pt]
Contact: \texttt{\{peng.1007\}@osu.edu} \\
}

\begin{document}
\maketitle
\begin{abstract}
Image tokens account for much of the compute cost of vision language models (VLMs), particularly at high resolution. Prior research has sought to reduce this cost by pruning tokens deemed redundant or uninformative, primarily through training-free approaches focusing on general visual understanding tasks. In this work, we show that these approaches incur substantial accuracy losses on text-rich images, where they are outperformed by a simple finetuning strategy that pools consecutive fixed-size groups of image tokens. However, fixed pooling is fundamentally limited in that it compresses all regions uniformly, despite differences in the amount of information they might contain. We introduce \textbf{\methodname}, a training-based approach that dynamically chunks image tokens using a lightweight boundary predictor. At 4$\times$ compression (i.e., using only 25\% of the original image tokens), \methodname retains 89\% of the uncompressed models' performance on text-heavy visual benchmarks and outperforms both fixed pooling (87\%) and training-free compression (82\%), while preserving 99\% performance on general tasks. Notably, the advantage persists under a more aggressive 8$\times$ compression:  we obtain 85\% retention compared with 81\% for fixed pooling. These gains hold across VLM families, image encoders, and language model sizes (up to 14B). Further analyses show that the learned boundaries are semantically meaningful, aligning closely with text-rich regions.
Code: \url{https://github.com/skai-research/VLVLM}. Website: \url{https://yusen-peng.github.io/VLVLM-website}. 
\end{abstract}

\begin{figure}[t]
    \centering
     \adjustbox{width=1.0\linewidth}{\includegraphics[width=1.0\linewidth]{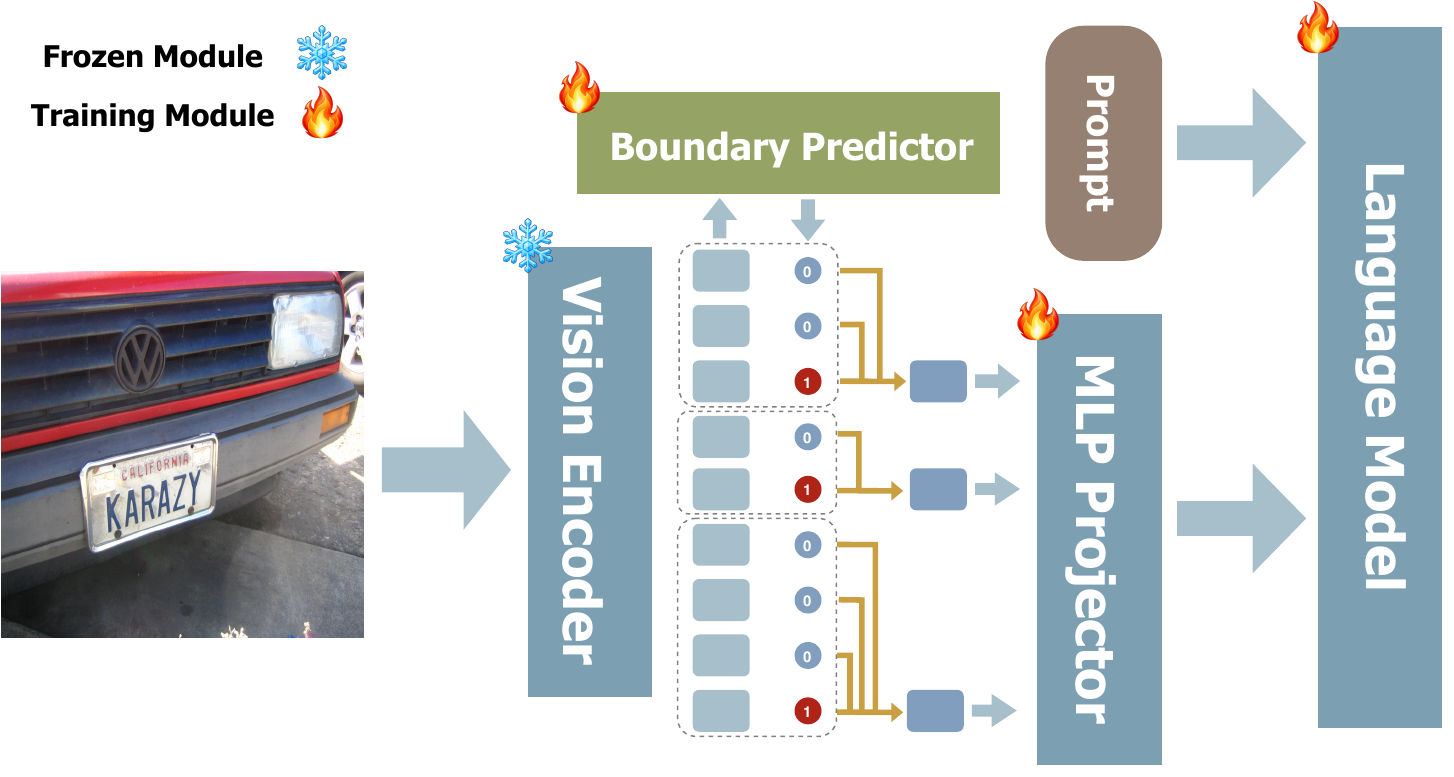}}
    \caption{\methodname architecture. Our proposed boundary predictor outputs a boundary mask that divides tokens into boundary and non-boundary tokens, where each group of consecutive non-boundary tokens is merged together with the subsequent boundary token.}
    \label{fig:DRIP}
\end{figure}

\section{Introduction}
Vision language models (VLMs) typically convert images into discrete token sequences using vision encoders which are then fed into the language model. At high resolution or in case of videos, this process can produce (tens of) thousands of visual tokens, incurring substantial computational overhead and undermining both efficiency and scalability~\citep{sparsevlm, prumerge, visiontrim}. 
Numerous approaches have been introduced in the literature to compress image token sequences, leveraging various heuristics based on attention patterns and similarity between visual and/or text representations ~\citep{EViT, ToMe, sparsevlm, fang2026pruneredundancypreserveessence, prumerge}. These approaches are largely training-free, in that they compress visual representations without adapting the language model to the compressed inputs. 

\begin{figure*}[ht]
    \centering
    \includegraphics[width=0.9\linewidth]{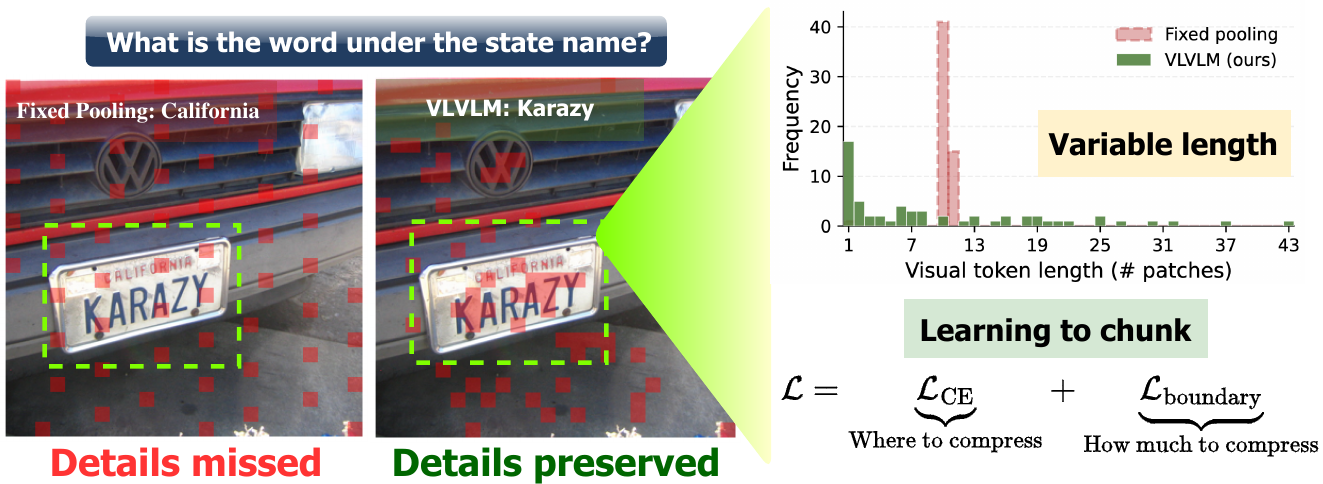}
    \caption{Our method \methodname outperforms baselines such as fixed pooling on text-centric visual tasks due to adaptive chunking.}
    \label{fig:teaser}
\end{figure*}

Our work is motivated by the observation that this mismatch between training and inference limits the preservation of finer-grained visual information in VLMs.  Despite preserving good performance on general visual understanding benchmarks,  training-free approaches incur substantial losses on tasks that rely on fine visual details such as understanding text-rich images and documents---capabilities that underpin most VLM use in the wild  \citep{chou2025visionarena}.
Finetuning is a natural solution to this issue; 
in our experiments, we indeed find that a simple finetuning strategy with fixed pooling that aggregates every fixed number of consecutive visual tokens surpasses training-free approaches in performance, especially on benchmarks that rely heavily on optical character recognition (OCR). However, since information in an image is not uniformly distributed, fixed pooling still incurs noticeable performance degradation compared to the uncompressed model (see \autoref{fig:teaser}). 

We introduce \textbf{\methodname} (\textbf{V}ariable-\textbf{L}ength Visual Tokens for Efficient \textbf{V}ision \textbf{L}anguage \textbf{M}odels), a new VLM architecture that groups consecutive image tokens into variable-length chunks (see \autoref{fig:DRIP}; \Sref{sec:method}). Inspired by recent work on learnable tokenization for language modeling~\citep{DTP, hnet}, where the non-uniform distribution of information is a well-known problem, we use a lightweight boundary predictor that takes each patch from the vision encoder and predicts whether it marks the end of a chunk. We average-pool the representations within each chunk to produce a single vision token, yielding a shorter sequence for the language model. We train the boundary predictor with an auxiliary loss that controls the token compression rate.

In our experiments with the LLaVA architecture~\citep{llava,llava1.5},  
we find that \methodname shows better performance than strong training-free and training-based baselines at compression rates of 4$\times$, 8$\times$, and 10$\times$, with the largest gains in text-rich visual understanding tasks (\Sref{sec:results}). These gains extend to stronger image encoders such as SigLIP2~\citep{tschannen2025siglip2multilingualvisionlanguage}, and also to a stronger underlying language model, Qwen-2.5 14B~\citep{qwen2.5}. 
Our approach consistently offers the best accuracy--FLOPs trade-off among all evaluated methods; it learns semantically meaningful token boundaries and remains compatible with complementary efficiency techniques, including FlashAttention and token compression within the LLM (\Sref{sec:discussion}).

\section{\methodname Architecture}
\label{sec:method}
\paragraph{Preliminaries.} VLMs typically take one or more images or videos and a text prompt as input and predict text as output. We limit our experiments to single image settings but the methods are generalizable. The input image $\mathbf{X} \in \mathbb{R}^{3\times H \times W}$ with is first converted to a sequence of patches of length $L$, which are encoded by a transformer encoder~\citep[ViT;][]{vit}. We refer to these encoded features as ``image tokens''. The tokens $\mathbf{Z} \in \mathbb{R}^{L \times D_\mathrm{img}}$ are then fed into a multi-layer perceptron (MLP) projector to align with text token representations, $\mathbf{H} \in \mathbb{R}^{L \times D_\mathrm{LM}}$, which are input to the language model along with the token embeddings of the text prompt.

\paragraph{General Structure.} 
Image patch sequences incur a substantial computational overhead. For example, with a patch size of 16 $\times$ 16 pixels, a single 1024 $\times$ 1024 pixel image yields 4096 image tokens, even before accounting for the text. We aim to reduce the number of image tokens to $L' = \phi \cdot L$, where $\phi$ is a predefined compression ratio. As illustrated in \autoref{fig:DRIP}, we insert a lightweight boundary predictor between the vision encoder and the MLP projector. The boundary predictor predicts a binary output for each patch determining whether a chunk ends with this patch. For each consecutive patch sequence with boundary labels $(0, \ldots, 1)$, we average their individual representations to obtain $\mathbf{Z}' \in \mathbb{R}^{L' \times D_\mathrm{img}}$, which are fed into the MLP projector.\footnote{In early experiments, other pooling methods performed worse (e.g., using only the boundary patch).} 

\begin{figure*}[t]
    \centering

    \begin{minipage}[b]{0.32\textwidth}
        \centering
        \includegraphics[width=\linewidth]{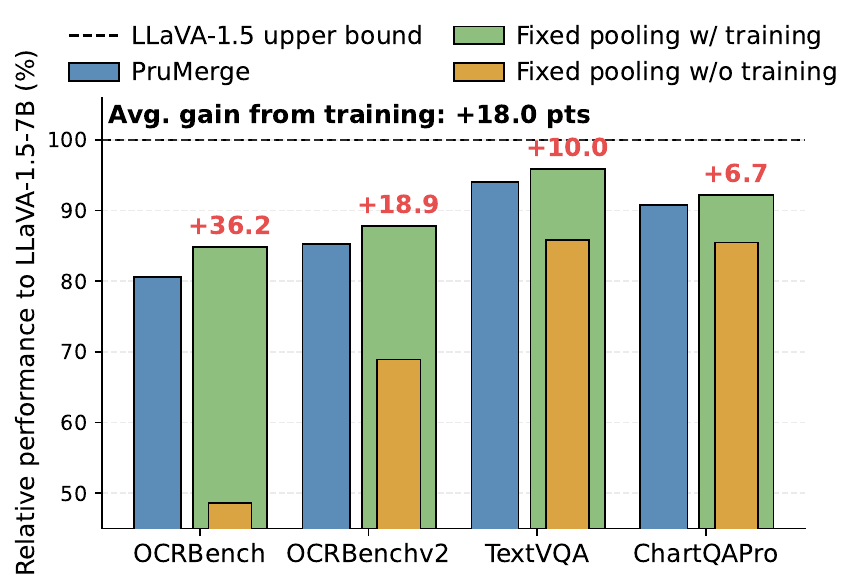}
        \caption*{(a) Results on training the LLM with simple fixed pooling.}
    \end{minipage}
    \hfill
    \begin{minipage}[b]{0.20\textwidth}
        \centering
        \includegraphics[width=\linewidth]{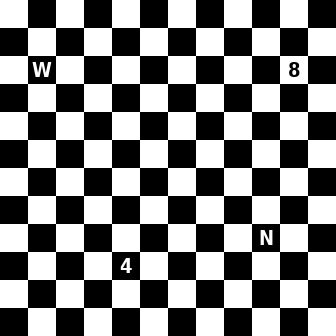}
        \caption*{(b) Example from synthetic dataset.}
    \end{minipage}
    \hfill
    \begin{minipage}[b]{0.42\textwidth}
        \centering
        \includegraphics[width=\linewidth]{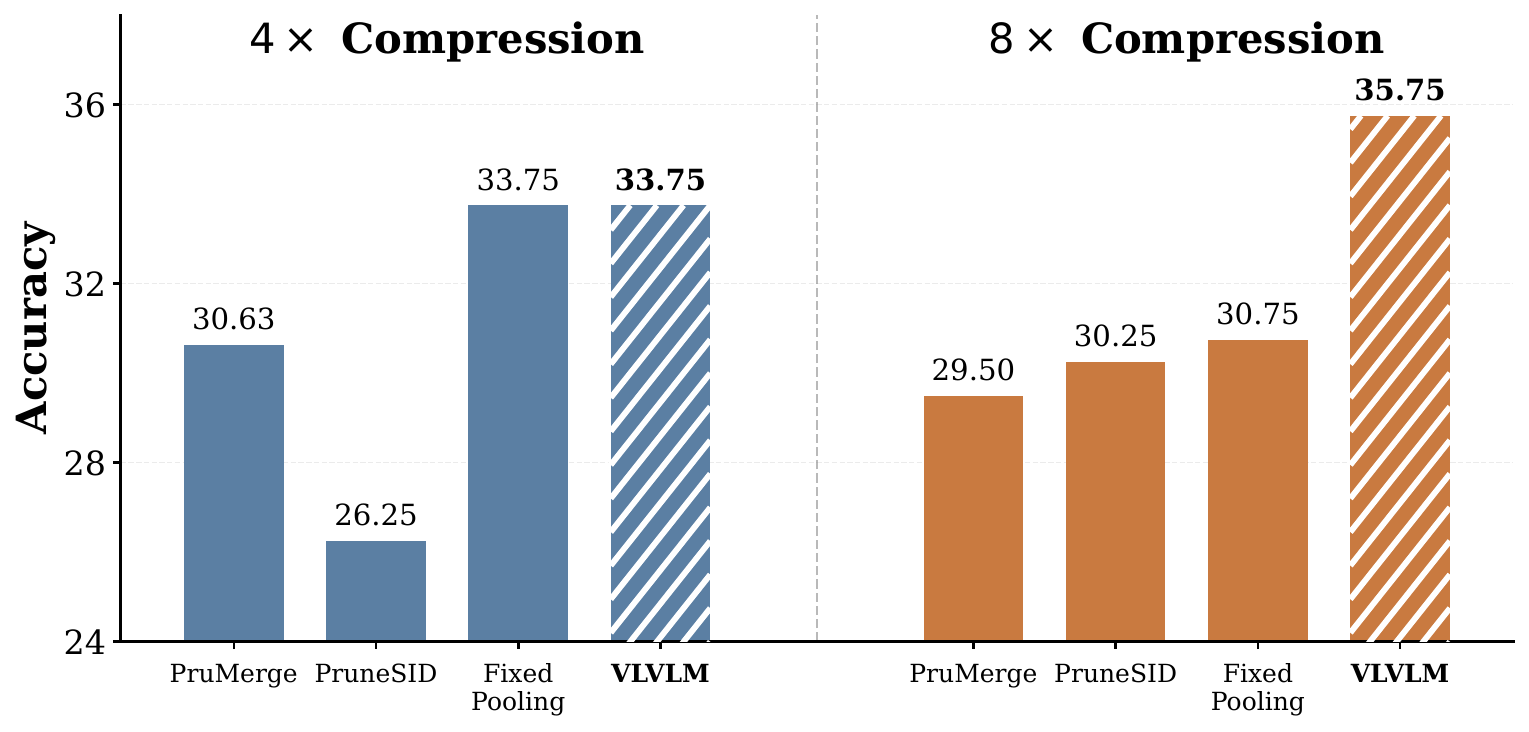}
        \caption*{(c) \methodname performs best on synthetic tasks, especially for $8\times$ compression.}
    \end{minipage}

    \caption{Finetuning with fixed pooling allows the model to largely recover performance and eventually surpass training-free methods on OCR-heavy tasks. Our controlled synthetic-data evaluation shows that fixed pooling cannot adapt to the image content, leading to suboptimal results.}
    \label{fig:three_figures}
\end{figure*}

\paragraph{Boundary Predictor.} 
The boundary predictor is implemented as a two-layer MLP with a sigmoid head. For representation $z_i$ at position $i$, it predicts a boundary probability $p_i$. During training, we obtain the exact boundary decisions, $b_i \in \{0, 1\}$, by sampling from a Bernoulli distribution defined by $p_i$. To keep the network differentiable, we adopt the Gumbel-Sigmoid reparameterization trick along with the straight-through estimator following \citet{DTP}, who introduced  learnable segmentation in text models. During inference, we select a subset of image tokens with the highest boundary probabilities such that the compression ratio  matches the specified compression budget. Further details of the methodology along with detailed algorithms are provided in the \Sref{sec:pseudocode} of supplementary material.

\paragraph{Boundary Loss.} Without constraints, the boundary predictor collapses to a degenerate solution during training (either all boundaries or no boundaries). To prevent this, in addition to the VLM finetuning cross-entropy objective, $\mathcal{L}_\text{CE}$, we introduce an auxiliary loss that encourages the boundary predictor to classify $(100*\phi)\%$ of image patches in a batch as boundaries, where $\phi$ is the predefined compression ratio. Formally, consider the boundary predictions for a batch $\pmb{b} \in \{0,1\}^{B \times L}$. We compute the number of boundaries per instance: $k_i = \sum_{l=1}^{L} \text{b}_{i,l}$. Assuming a Binomial distribution $K \sim \mathrm{Binomial}(L, \phi)$, the boundary loss is defined as the negative log-likelihood of the number of boundary patches under this distribution~\citep{DTP},
\begin{equation}
\label{eq:binomial}
\mathcal{L}_{\text{boundary}} = -\frac{1}{B L} \sum_{i=1}^{B}
\log \left[ \binom{L}{k_i} \phi^{k_i} (1-\phi)^{L - k_i} \right].
\end{equation}Intuitively, this loss discourages deviations from the expected number of boundaries, $L \cdot \phi$, pushing the model to preserve a stable compression ratio. Setting $\phi$ to 1, this loss will be minimized when all patches are predicted as boundaries; setting it to 0 will result in no boundaries being predicted. The final training loss is:  $\mathcal{L_\text{total}} = \mathcal{L}_\text{CE} + \mathcal{L}_\text{boundary}$.

\section{Experimental Setup}
\label{sec:exp-setup}
\paragraph{Finetuning Recipe.} We conduct our main experiments with the LLaVA-1.5 SFT dataset containing 665K examples \citep{llava1.5}, adopting their finetuning setup and hyperparameter configuration: hyperparameter and training details are presented in the \Sref{sec:imple_details} of supplementary material. Our language backbone is vicuna-1.5-7B~\citep{vicuna}, and we use CLIP ViT-L-14~\citep{CLIP} as the image encoder with an input resolution of $336\times336$. In the token alignment or ``pretraining'' phase~\citep{llava}, we train only the MLP projectors and the boundary predictor while freezing all other components; in the subsequent instruction finetuning phase~\citep{llava}, we freeze the image encoder and update all remaining modules. To validate if our results can generalize beyond CLIP encoders, we also conduct experiments with a different image encoder, SigLIP2, where we use the pretrained SigLIPv2 ViT-L model~\citep{tschannen2025siglip2multilingualvisionlanguage} with patch size of 16. To understand the impact of the backbone language model, we also train a variant with Qwen2.5-14B-instruct~\citep{qwen2.5}.

\begin{table*}[ht]
    \centering
    \caption{Results on LLaVA 1.5 7B. The {\setlength{\fboxsep}{1pt}\colorbox{green!10}{best}} and \underline{second best} results are highlighted among {\setlength{\fboxsep}{1pt}\colorbox{cyan!10}{training-free}} and {\setlength{\fboxsep}{1pt}\colorbox{orange!10}{training-based}} methods. We denote with an asterisk ($^*$) statistically significant improvements relative to fixed pooling. Avg. Ret. indicates average retention in performance across tasks compared with the uncompressed baseline. Detailed results for general visual understanding tasks (others) can be found in \autoref{tab:official_llava_others} in \Sref{sec:coarse_grained} of supplementary material.}

    \label{tab:official_llava_ocr}
    \adjustbox{width=0.9\textwidth}{
    \small
    \begin{tabular}{ccccccccc}
        \toprule
        \textbf{\thead{Model}} & \textbf{\thead{TextVQA}} & \textbf{\thead{OCRBench}} & \textbf{\thead{OCRBenchv2}} & \textbf{\thead{DocVQA}} & \textbf{\thead{ChartQAPro}} & \textbf{\thead{Avg. Ret.\\(OCR)}} & \textbf{\thead{Avg. Ret.\\(others)}} & \textbf{\thead{TFLOPs}} \\
        \midrule
        \rowcolor{gray!20}\multicolumn{9}{c}{upper bound (keep 576/576 tokens out of the image encoder)} \\
        LLaVA-1.5-7B & 58.16 & 18.5 & 23.8 & 25.61 & 12.04 & 100\% & 100\% & 8.89 \\
        \midrule
        \rowcolor{gray!20}\multicolumn{9}{c}{$4\times$ compression (keep 144/576 tokens out of image encoder)} \\   
        \cellcolor{cyan!10}PruMerge & 54.69 & 14.9 & 20.3 & 16.37 & 10.93 & 82.91\% & 98.14\% & 3.18(2.8$\times$) \\
        \cellcolor{cyan!10} PruneSID & 53.03 & 14.5 & 19.4 & 13.40 & 10.38 & 77.92\% & 96.06\% & 3.16(2.8$\times$) \\
        \cellcolor{cyan!10}SparseVLM & 55.10 & 15.2 & \underline{21.3} & 17.33 & \cellcolor{green!10}\textbf{11.46} & 85.85\% &  96.64\% & 3.74(2.3$\times$) \\
        \cellcolor{orange!10}Perceiver & 53.10 & 13.4 & 19.1 & 13.83 & 10.18 & 76.50\% & 94.10\% & 3.17(2.8$\times$) \\        
        \cellcolor{orange!10}fixed pooling & \underline{55.74} & 15.7 & 20.9 & \underline{18.78} & \underline{11.10} & \underline{86.80\%} & \underline{99.16\%} & 3.16(2.8$\times$) \\
        \cellcolor{orange!10}fixed (2D) & 53.37 & 15.7 & \cellcolor{green!10}\textbf{21.9} & 18.60 & 10.67 & 85.97\% & \cellcolor{green!10}\textbf{100.11\%} & 3.16(2.8$\times$)  \\
        \cellcolor{orange!10}\textbf{\methodname} & \cellcolor{green!10}\textbf{55.84} & \cellcolor{green!10}\textbf{16.5} & 20.9 & \cellcolor{green!10}\textbf{20.39}\textsuperscript{*} & 10.91 & \cellcolor{green!10}\textbf{88.65\%} & 99.05\% & 3.18(2.8$\times$) \\

        \midrule
        \rowcolor{gray!20}\multicolumn{9}{c}{$8\times$ compression (keep 72/576 tokens out of the image encoder)} \\
        \cellcolor{cyan!10}PruMerge & \underline{54.46} & \underline{14.6} & 18.4 & 14.28 & 10.48 & 78.53\% & 94.31\% & 2.22(4.0$\times$) \\
        \cellcolor{cyan!10}PruneSID & 53.14 & 13.3 & 18.6 & 12.78 & 10.62 & 75.90\% & 95.30\% & 2.21(4.0$\times$) \\
        \cellcolor{cyan!10}SparseVLM & 52.93 & 11.0 & 18.2 & 11.62 & \cellcolor{green!10}\textbf{10.98} & 72.70\% & 91.35\% & 2.87(3.1$\times$) \\
        \cellcolor{orange!10}Perceiver & 52.78 & 13.2 & 19.0 & 14.24 & 9.98 & 76.08\% & 95.13\% & 2.21(4.0$\times$) \\
        \cellcolor{orange!10}fixed pooling & 54.05 & 14.3 & 19.5 & 16.00 & 10.81 & \underline{80.88\%} & 93.82\% & 2.21(4.0$\times$) \\
        \cellcolor{orange!10}fixed (2D) & 51.54 & 13.6 & \cellcolor{green!10}\textbf{20.4} & \underline{16.30} & 9.39 & 77.89\% & \cellcolor{green!10}\textbf{98.24\%} & 2.21(4.0$\times$) \\                                \cellcolor{orange!10}\textbf{\methodname} & \cellcolor{green!10}\textbf{55.05}\textsuperscript{*} & \cellcolor{green!10}\textbf{15.6} & \underline{20.1} & \cellcolor{green!10}\textbf{17.59}\textsuperscript{*} & \underline{10.94} & \cellcolor{green!10}\textbf{84.59\%} & \underline{96.79\%} & 2.23(4.0$\times$) \\

        \midrule
        \rowcolor{gray!20}\multicolumn{9}{c}{$10\times$ compression (keep 58/576 tokens out of the image encoder)} \\
        \cellcolor{cyan!10}PruMerge & \cellcolor{green!10}\textbf{54.01} & 13.7 & 17.9 & 13.76 & 10.09 & 75.93\% & 92.30\% & 2.02(4.4$\times$) \\
        \cellcolor{cyan!10}PruneSID & 52.59 & 13.1 & 18.6 & 12.33 & 10.42 & 74.81\% & 94.43\% & 2.02(4.4$\times$) \\
        \cellcolor{cyan!10}SparseVLM & 52.15 & 10.5 & 17.0 & 10.33 & \underline{11.19} & 70.22\% & 89.11\% & 2.70(3.3$\times$) \\
        \cellcolor{orange!10}Perceiver & 52.47 & 13.6 & \underline{19.2} & 13.81 & 10.32 & 76.81\% & 94.36\% & 2.01(4.4$\times$) \\
        
        \cellcolor{orange!10}fixed pooling & 53.40 & \underline{13.9} & 19.1 & \underline{15.32} & \cellcolor{green!10}\textbf{11.25} & \underline{80.09\%} & \cellcolor{green!10}\textbf{95.54\%} & 2.01(4.4$\times$) \\
        \cellcolor{orange!10}\textbf{\methodname} & \underline{53.87} & \cellcolor{green!10}\textbf{14.6} & \cellcolor{green!10}\textbf{19.8} & \cellcolor{green!10}\textbf{16.60}\textsuperscript{*} & 10.65 & \cellcolor{green!10}\textbf{81.60\%} & \underline{95.07\%} & 2.04(4.4$\times$) \\

        
        \bottomrule
    \end{tabular}}
\end{table*}

\paragraph{Baselines.} We compare \methodname with the original \textbf{uncompressed model}, three training-free baselines, and three training-based baselines. For the training-free methods, we include three state-of-the-art methods: \textbf{LLaVA-PruMerge}~\citep{prumerge} which leverages both class-attention and cosine similarity to cluster the image features produced by ViTs; \textbf{PruneSID}~\citep{fang2026pruneredundancypreserveessence} which uses low-rank PCA decomposition to prune redundant image tokens; \textbf{SparseVLM}~\citep{sparsevlm} which adaptively prunes image tokens during LLM layers conditioned on prompts. For the training-based methods, we include \textbf{Perceiver}~\citep{jaegle2021perceivergeneralperceptioniterative}, adopted in BLIP2~\citep{li2023blip2bootstrappinglanguageimagepretraining} and Llama3~\citep{grattafiori2024llama3herdmodels}, which uses a cross-attention module to project a long sequence to a fixed-sized set of latents, and \textbf{fixed pooling}, which merges tokens by aggregating every fixed number of consecutive tokens in the one-dimensional sequence. We also consider \textbf{2D spatial fixed pooling}, which merges tokens for each spatial window. We present our comparison with more training-free and training-based baselines in the following \Sref{sec:more_baselines}. We evaluate all compression methods, including \methodname, under three compression settings: $4 \times$ ($\phi=0.25$), $8\times$ ($\phi=0.125$), and $10\times$ ($\phi=0.1$).

\paragraph{Evaluation.}
Text-centric benchmarks are specifically designed to assess how well VLMs handle text perception, recognition, and comprehension within images; in this work, we adopt TextVQA~\citep{TextVQA}, OCRBench~\citep{OCRBench}, OCRBench v2~\citep{OCRBenchv2}, DocVQA~\citep{DocVQA}, and ChartQAPro~\citep{ChartQAPro}. We further evaluate on a more recent high-resolution-image benchmark, MME-realworld~\citep{zhang2025mmerealworldmultimodalllmchallenge}. We also evaluate our method on nine general (i.e., not text-specific) VQA benchmarks. Further benchmark details can be found in the \Sref{sec:benchmark_details} of supplementary material. For all experiments, we apply McNemar's test~\citep{mcnemar1947sampling} to assess whether the observed performance improvements over the baselines are statistically significant.\footnote{McNemar's test is not applicable for free-response benchmarks (LLaVA-B~\citep{llava}, MM-Vet~\citep{MM-Vet}) and benchmarks without public available ground truth (VQAv2~\citep{vqav2}).} For efficiency evaluation, we use fvcore~\citep{fvcore} to measure TFLOPs (single forward pass with a batch size of 1).

\section{Results and Analyses}
\label{sec:results}
\subsection{Main Results}
\paragraph{Motivating Experiments.} 
To examine the roles of finetuning and variable-length patches, we conduct two experiments: we first compare fixed pooling with and without finetuning, then evaluate fixed and \methodname on a controlled task requiring the preservation of localized visual details. \autoref{fig:three_figures}(a) compares fixed pooling with and without finetuning with PruMerge at 4$\times$ compression (evaluation results in \autoref{tab:motivation} in supplementary material). Finetuning substantially improves fixed pooling performance across all four benchmarks, outperforming PruMerge. These results highlight the importance of training the LLM to make use of compressed visual tokens.
To examine the limitations of uniform compression, we synthesize a controlled task, in which the information needed to answer a question is confined to a small part of an otherwise repetitive image. Each image contains a black-and-white checkerboard with one randomly sampled character placed in a random cell within each quadrant (\autoref{fig:three_figures}(b)). For each image, we construct four questions asking the model to identify the character in each quadrant. \autoref{fig:three_figures}(c) shows that our \methodname matches fixed pooling at 4$\times$ compression but outperforms it along with all other baselines at $8\times$ compression. This suggests that adaptive boundaries can better preserve localized finer-grained information in images. See details of the synthetic dataset in \Sref{sec:imple_details} of supplementary material.

\begin{table*}[t]
    \centering    
    \caption{Results on LLaVA 1.5 7B with SigLIP2 image encoder. Detailed results for general visual understanding tasks (others) can be found in \autoref{tab:official_siglip_others} in \Sref{sec:coarse_grained} of supplementary material.}

    \adjustbox{width=0.9\textwidth}{
    \small
    \begin{tabular}{ccccccccc}
        \toprule
        \textbf{\thead{Model}} & \textbf{\thead{TextVQA}} & \textbf{\thead{OCRBench}} & \textbf{\thead{OCRBenchv2}} & \textbf{\thead{DocVQA}} & \textbf{\thead{ChartQAPro}} & \textbf{\thead{Avg. Ret.\\(OCR)}} & \textbf{\thead{Avg. Ret.\\(others)}} & \textbf{\thead{TFLOPs}} \\
        \midrule

        \rowcolor{gray!20}\multicolumn{9}{c}{upper bound (keep 576/576 tokens out of the image encoder)} \\
        SigLIP2 ViT & 60.47 & 36.2 & 36.9 & 28.13 & 11.70 & 100\% & 100\% & 8.89 \\

        \midrule        \rowcolor{gray!20}\multicolumn{9}{c}{$4\times$ compression (keep 144/576 tokens out of image encoder)} \\
        \cellcolor{orange!10}Perceiver & 57.29 & 29.8 & 32.2 & 18.26 & 10.16 & 83.22\% & 94.73\% & 3.16(2.8$\times$) \\
        \cellcolor{orange!10}fixed pooling & \cellcolor{green!10}\textbf{58.73} & \cellcolor{green!10}\textbf{31.8} & \cellcolor{green!10}\textbf{33.0} & \cellcolor{green!10}\textbf{21.55} & 10.69 & \cellcolor{green!10}\textbf{88.47\%} & \cellcolor{green!10}\textbf{97.36\%} & 3.16(2.8$\times$) \\
        \cellcolor{orange!10}\textbf{\methodname} &  \underline{57.88} & \underline{31.1} & \underline{32.5} & \underline{20.71} & \cellcolor{green!10}\textbf{11.12} & \underline{87.67\%} & \underline{96.78\%} & 3.18(2.8$\times$) \\
        \midrule        \rowcolor{gray!20}\multicolumn{9}{c}{$8\times$ compression (keep 72/576 tokens out of the image encoder)} \\
        \cellcolor{orange!10}Perceiver & 55.96 & \underline{29.6} & \underline{32.0} & 17.34 & 10.75 & 82.91\% & 94.84\% & 2.21(4.0$\times$) \\
        \cellcolor{orange!10}fixed pooling & \cellcolor{green!10}\textbf{56.73} & 29.2 & 30.9 & 17.51 & \cellcolor{green!10}\textbf{11.18} & 83.20\% & \underline{95.03\%} & 2.21(4.0$\times$) \\
        \cellcolor{orange!10}\textbf{\methodname} & \underline{56.72} & \cellcolor{green!10}\textbf{31.1*} & \cellcolor{green!10}\textbf{32.2} & \cellcolor{green!10}\textbf{20.54*} & \underline{10.81} & \cellcolor{green!10}\textbf{86.47\%} & \cellcolor{green!10}\textbf{95.70\%} & 2.23(4.0$\times$) \\        

        \midrule \rowcolor{gray!20}\multicolumn{9}{c}{$10\times$ compression (keep 58/576 tokens out of the image encoder)} \\
        \cellcolor{orange!10}Perceiver & \underline{56.46} & 28.3 & \textbf{30.9} & 16.84 & \underline{10.89} & 81.64\% & \underline{94.85\%} & 2.01(4.4$\times$) \\
        \cellcolor{orange!10}fixed pooling & 55.99 & \underline{30.3} & 29.9 & \underline{16.97} & 10.61 & \underline{81.72\%} & 94.81\% & 2.01(4.4$\times$) \\        \cellcolor{orange!10}\textbf{\methodname} & \cellcolor{green!10}\textbf{57.33*} & \cellcolor{green!10}\textbf{30.5} & \cellcolor{green!10}\textbf{30.9} & \cellcolor{green!10}\textbf{19.08*} & \cellcolor{green!10}\textbf{10.93} & \cellcolor{green!10}\textbf{84.81\%} & \cellcolor{green!10}\textbf{95.95\%} & 2.04(4.4$\times$) \\        
        \bottomrule
    \end{tabular}}
    \label{tab:official_siglip_ocr}    
\end{table*}

\paragraph{Results on LLaVA-1.5 7B.} We summarize our main results for text-intensive tasks and average performance on other tasks in \autoref{tab:official_llava_ocr}. Overall, \methodname outperforms all baselines on the majority of tasks. Fixed pooling consistently outperforms training-free methods (PruMerge, PruneSID, and SparseVLM) and the training-based Perceiver. On OCR benchmarks, dynamic patching consistently outperforms fixed pooling across all compression ratios, retaining 89\% performance compared to the uncompressed LLaVA model under moderate compression ($4\times$) and up to 85\% performance under aggressive compression ($8\times$ and $10\times$), outperforming both fixed pooling ($4\times$: 87\%, $8\times$: 81\%) and training-free compression ($4\times$: 82\%, $8\times$: 78\%). On coarse-grained VQA benchmarks, \methodname still well preserves its performance, reaching more than 99\% performance retention under $4\times$ compression. Detailed benchmark-level results are presented in \autoref{tab:official_llava_others} of supplementary material. We further evaluate our method against baselines on a more recent benchmark with high-resolution images from real-world scenarios called MME-realworld~\citep{zhang2025mmerealworldmultimodalllmchallenge}. \autoref{tab:mme_realworld} shows that \methodname outperforms other baselines especially on tasks subsets like ``OCR'' and ``Diagram and Table''. While our method \methodname achieves comparable FLOPs to other compression baselines, In \Sref{sec:efficiency_details} of supplementary material, we present more comprehensive efficiency analyses regarding benchmark-level LLM prefill latency (\autoref{tab:llava_latency} and \autoref{tab:latency}), reduced KV cache and GPU memory (\autoref{fig:memory_metrics}), flash-attention training speedup (\autoref{tab:flash_attn}), and FLOP-performance tradeoff (\autoref{fig:tradeoff_full}).

\begin{table}[t]
    \centering
    
    \caption{Results on High-Resolution MME-RealWorld benchmark.}
    
    \adjustbox{width=1.0\linewidth}{
    \begin{tabular}{ccccccccc}
        \toprule
        \textbf{\thead{Model}} & \textbf{\thead{monitoring}} & \textbf{\thead{OCR}} & \textbf{\thead{Diagram \\and Table}} & \textbf{\thead{Autonomous \\Driving}} & \textbf{\thead{Remote \\Sensing}} & \textbf{\thead{Overall}} & \textbf{\thead{Avg. Ret.}}  \\
        \midrule
        \rowcolor{gray!20}\multicolumn{8}{c}{upper bound} \\
        LLaVA & 19.22 & 43.62 & 20.21 & 26.89 & 22.74 & 28.09 & 100\% \\
        \midrule
        \rowcolor{gray!20}\multicolumn{8}{c}{$4\times$ compression} \\
        \cellcolor{cyan!10}PruMerge & 19.31 & 42.65 & 20.27 & 26.94 & 22.63 & 27.87 & 99.22\% \\
        \cellcolor{cyan!10}PruneSID & 19.03 & 43.14 & 20.61 & 26.64 & \textbf{28.09} & 28.12 & 100.11\%  \\

        \cellcolor{orange!10}fixed pooling & \textbf{21.95} & 44.16 & 20.43 & 26.20 & 24.48 & 28.69 & 102.14\% \\        \cellcolor{orange!10}\textbf{\methodname} & 20.26 & \textbf{48.24} & \textbf{21.79} & \textbf{27.49} & 26.86 & \textbf{30.77} & \cellcolor{green!10}\textbf{109.54\%} \\ 

        \rowcolor{gray!20}\multicolumn{8}{c}{$8\times$ compression} \\
        \cellcolor{cyan!10}PruMerge & 19.31 & 42.46 & 20.27 & 26.97 & 22.66 & 27.82 & 99.04\% \\
        \cellcolor{cyan!10}PruneSID & 19.31 & 42.89 & 20.49 & 26.64 & 22.74 & 28.03 & 99.79\% \\
        \cellcolor{orange!10}fixed pooling & 20.95 & \textbf{47.06} & 20.89 & 27.35 & 26.57 & 30.20 & 107.51\%  \\        \cellcolor{orange!10}\textbf{\methodname} & \textbf{21.86} & 46.95 & \textbf{21.44} & \textbf{27.43} & \textbf{26.97} & \textbf{30.44} & \cellcolor{green!10}\textbf{108.37\%} \\
        \midrule
    \end{tabular}}    
    \label{tab:mme_realworld}
\end{table}
\paragraph{Impact of Vision Encoder.} To examine whether \methodname's benefits extend beyond the CLIP encoder used in the previous experiment, we replace it with SigLIP2 and retrain the models at three compression rates. As shown in \autoref{tab:official_siglip_ocr}, this replacement improves the uncompressed model's performance on four of the five text-rich benchmarks, with particularly large gains on OCRBench and OCRBench v2. With this stronger baseline, \methodname slightly trails fixed pooling at $4\times$ compression (87.7\% vs. 88.5\% performance retention), but outperforms it by more than 3 points at $8\times$ and $10\times$.

\paragraph{Impact of the Underlying Language Model.} 
To examine whether \methodname's benefits extend to a different/larger language model, we replace Vicuna-7B with Qwen2.5-14B-Instruct while retaining the CLIP vision encoder. This replacement expectedly improves uncompressed performance across all five text-rich benchmarks (\autoref{tab:official_qwen_ocr}) while increasing TFLOPs due to its larger size (from 8.9 to 17.7). \methodname achieves the highest average performance retention on both text-rich and general visual understanding benchmarks at all three compression rates.

\begin{table*}[ht]
    \centering
    \caption{Results on LLaVA 1.5 with Qwen2.5-14B-instruct LLM. Detailed results for general visual understanding tasks (others) can be found in \autoref{tab:official_qwen_others} in \Sref{sec:coarse_grained} of supplementary material.}
    
    \adjustbox{width=0.9\textwidth}{
    \small
    \begin{tabular}{ccccccccc}
        \toprule
        \textbf{\thead{Model}} & \textbf{\thead{TextVQA}} & \textbf{\thead{OCRBench}} & \textbf{\thead{OCRBenchv2}} & \textbf{\thead{DocVQA}} & \textbf{\thead{ChartQAPro}} & 
        \textbf{\thead{Avg. Ret.\\(OCR)}} & \textbf{\thead{Avg. Ret.\\(others)}} & \textbf{\thead{TFLOPs}} \\
        \midrule
        \rowcolor{gray!20}\multicolumn{9}{c}{upper bound (keep 576/576 tokens out of the image encoder)} \\
        LLaVA Qwen2.5-14B & 61.25 & 19.3 & 29.1 & 29.44 & 13.45 & 100\% & 100\% & 17.71 \\
        \midrule
        \rowcolor{gray!20}\multicolumn{9}{c}{$4\times$ compression (keep 144/576 tokens out of image encoder)} \\
        \cellcolor{cyan!10}PruMerge & 56.95 & 14.9 & 24.6 & 17.19 & \underline{12.56} & 81.29\% & 94.80\% & 5.62(3.2$\times$) \\
        \cellcolor{cyan!10} PruneSID & 56.28 & 14.7 & 24.4 & 15.77 & 11.66 & 78.43\% & 95.44\% & 5.60(3.2$\times$) \\        \cellcolor{orange!10}Perceiver & 55.11 & 13.5 & 23.8 & 13.89 & 11.84 & 75.38\% & 92.47\% & 5.60(3.2$\times$) \\
        \cellcolor{orange!10}fixed pooling & \cellcolor{green!10}\textbf{59.06} & \underline{17.0} & \underline{26.2} & \underline{21.48} & \cellcolor{green!10}\textbf{12.91} & \underline{88.69\%} & \underline{96.31\%} & 5.60(3.2$\times$) \\
        \cellcolor{orange!10}\textbf{\methodname} & \underline{58.76} & \cellcolor{green!10}\textbf{18.5} & \cellcolor{green!10}\textbf{26.6} & \cellcolor{green!10}\textbf{23.12}\textsuperscript{*} & \underline{12.89} & \cellcolor{green!10}\textbf{91.51\%} & \cellcolor{green!10}\textbf{98.86\%} & 5.63(3.2$\times$) \\ 
        \midrule
        \rowcolor{gray!20}\multicolumn{9}{c}{$8\times$ compression (keep 72/576 tokens out of the image encoder)} \\
        \cellcolor{cyan!10}PruMerge & \underline{56.23} & 13.9 & 23.1 & 15.29 & 12.29 & 77.30\% & 91.91\% & 3.61(4.9$\times$) \\
        \cellcolor{cyan!10} PruneSID & 56.10 & 14.0 & 23.6 & 14.86 & 12.48 & 77.69\% & \underline{94.24\%} & 3.58(4.9$\times$) \\
        \cellcolor{orange!10}Perceiver & 53.28 & 11.0 & 22.6 & 10.86 & 11.51 & 68.82\% & 90.81\% & 3.58(4.9$\times$) \\
        \cellcolor{orange!10}fixed pooling & 55.86 & \underline{14.8} & \underline{24.9} & \underline{17.14} & \underline{12.90} & \underline{81.51\%} & 93.54\% & 3.58(4.9$\times$) \\
        \cellcolor{orange!10}\textbf{\methodname} & \cellcolor{green!10}\textbf{57.73}\textsuperscript{*} & \cellcolor{green!10}\textbf{16.9}\textsuperscript{*} & \cellcolor{green!10}\textbf{25.9} & \cellcolor{green!10}\textbf{20.56}\textsuperscript{*} & \cellcolor{green!10}\textbf{13.68} & \cellcolor{green!10}\textbf{88.47\%} & \cellcolor{green!10}\textbf{95.34\%} & 3.61(4.9$\times$) \\
        \midrule
        \rowcolor{gray!20}\multicolumn{9}{c}{$10\times$ compression (keep 58/576 tokens out of the image encoder)} \\  \cellcolor{cyan!10}PruMerge & \underline{56.29} & \underline{13.8} & 22.9 & 13.77 & \underline{12.19} & 75.90\% & 91.04\% & 3.18(5.5$\times$) \\
        \cellcolor{cyan!10} PruneSID & 55.30 & 12.8 & 23.5 & 14.37 & 11.93 & 74.97\% & \underline{94.05\%} & 3.16(5.5$\times$) \\
        \cellcolor{orange!10}Perceiver & 48.57 & 2.7 & 14.4 & 8.54 & 11.72 & 51.78\% & 73.26\% & 3.16(5.5$\times$) \\
        \cellcolor{orange!10}fixed pooling & 55.92 & 13.5 & \underline{24.5} & \underline{15.96} & \cellcolor{green!10}\textbf{13.12} & \underline{79.43\%} & 93.17\% & 3.16(5.5$\times$) \\
        \cellcolor{orange!10}\textbf{\methodname} & \cellcolor{green!10}\textbf{56.45} & \cellcolor{green!10}\textbf{14.4} & \cellcolor{green!10}\textbf{24.6} & \cellcolor{green!10}\textbf{17.18}\textsuperscript{*} & 12.02 & \cellcolor{green!10}\textbf{79.80\%} & \cellcolor{green!10}\textbf{94.57\%} & 3.22(5.5$\times$) \\
        \bottomrule
    \end{tabular}}
    \label{tab:official_qwen_ocr}
\end{table*}

\begin{table}[ht]
    \centering
    \caption{Results on continued finetuning on Qwen3VL.}
    \adjustbox{width=1.0\linewidth}{
    \begin{tabular}{cccccc}
        \toprule
        \textbf{\thead{Model}} & \textbf{\thead{TextVQA}} & \textbf{\thead{OCRBench}} & \textbf{\thead{OCRBenchv2}} & \textbf{\thead{ChartQAPro}} & \textbf{\thead{Avg. Ret.}}  \\
        \midrule
        \rowcolor{gray!20}\multicolumn{6}{c}{upper bound} \\
        Qwen3VL-4B & 77.99 & \textbf{85.5} & \textbf{68.4} & 26.57 & -- \\
        +SFT@ 65K & \textbf{81.49} & 83.9 & 67.2 & \textbf{27.89} & 100\% \\
        \midrule
        \rowcolor{gray!20}\multicolumn{6}{c}{\textit{Additional} $4\times$ compression} \\
        \cellcolor{cyan!10}PruneSID & \underline{71.23} & 49.9 & 46.7 & \cellcolor{green!10}\textbf{23.16}& \underline{74.85\%} \\                \cellcolor{orange!10}fixed pooling@65K & 70.50 & \underline{51.1} & \cellcolor{green!10}\textbf{51.3} & \underline{19.58} & 73.49\% \\
        \cellcolor{orange!10}\textbf{\methodname}@65K & \cellcolor{green!10}\textbf{76.20}\textsuperscript{*} & \cellcolor{green!10}\textbf{54.6}\textsuperscript{*} & \underline{51.2} & 19.08 & \cellcolor{green!10}\textbf{75.80\%} \\ 
        \midrule
    \end{tabular}}    
    \label{tab:qwen3vl}
\end{table}

\begin{table}[ht]
    \centering
    
    \caption{Qwen3VL Experiment Ablation. Both initialization and continued training are crucial for stronger performance.}    
    \adjustbox{width=1.0\linewidth}{
    \begin{tabular}{cccccc}
        \toprule
        \textbf{\thead{Model}} & \textbf{\thead{TextVQA}} & \textbf{\thead{OCRBench}} & \textbf{\thead{OCRBenchv2}} & \textbf{\thead{ChartQAPro}} & \textbf{\thead{Avg. Ret.}}  \\
        \midrule
        \rowcolor{gray!20}\multicolumn{6}{c}{upper bound} \\
        Qwen3VL-4B & 77.99 & \textbf{85.5} & \textbf{68.4} & 26.57 & -- \\
        +SFT@ 65K & \textbf{81.49} & 83.9 & 67.2 & \textbf{27.89} & 100\% \\
        \rowcolor{gray!20}\multicolumn{6}{c}{\textit{Additional} $4\times$ compression} \\      
        \cellcolor{orange!10}\textbf{\methodname}@65K & \textbf{76.20} & \textbf{54.6} & \textbf{51.2} & 19.08 & \cellcolor{green!10}\textbf{75.80\%} \\
        \hdashline
        \cellcolor{orange!10}\textbf{\methodname}@65K w/o init & 73.59 & 51.5 & 49.4 & 17.63 & 72.10\% \\
        \cellcolor{cyan!10}\textbf{\methodname}@65K w/o train & 75.00 & 50.1 & 48.5 & \textbf{19.77} & 73.70\% \\
        \midrule
    \end{tabular}}    
    \label{tab:qwen3vl_ablation}
\end{table}

\paragraph{Adapting an Already Trained VLM.} We next examine whether \methodname can be integrated into an existing VLM through limited continued finetuning. We transfer the learned boundary predictor from our SigLIP2 experiments to Qwen3VL-4B\footnote{In Qwen3VL, after image encoding, every $2\times2$ group of neighboring tokens are shuffled into a single ``mega-token''; we let the transferred boundary predictor assign boundary probabilities to original image tokens before shuffling, and mean pool the boundary probabilities after shuffling, in which ``mega-tokens'' are downsampled. A visual illustration is provided at \autoref{fig:qwen3vl_pipeline} of \Sref{sec:imple_details} in the supplementary material.}, introducing a 4$\times$ token compression, and continue finetuning on 65K examples, approximately 10\% of LLaVA-665K dataset. As shown in \autoref{tab:qwen3vl}, under the same finetuning budget, \methodname outperforms fixed pooling on TextVQA and OCRBench, respectively, while obtaining slightly lower scores on OCRBench v2 and ChartQAPro. On average, \methodname reaches 75.80\% performance retention of uncompressed Qwen3VL, surpassing both PruneSID (74.85\%) and fixed pooling (73.49\%). These results provide initial evidence that the benefits of learned boundaries can transfer to an already trained VLM with limited additional finetuning. Because Qwen3VL processes images at their native resolution without resizing, the efficiency improvements are more pronounced: for an image with more than 3700 patches, TFLOPs drop from 40.3 to 17.4 with $4\times$ compression. However, performance gaps on text-centric, fine-grained tasks remain relative to the uncompressed model, which we speculate could be closed with a larger training budget. We additionally report benchmark performance on multiple coarse-grained VQA benchmarks in \autoref{tab:Qwenvl_others} in \Sref{sec:coarse_grained} supplementary material, in which all methods maintain strong performance under $4\times$ compression. In our Qwen3VL experiment setting, we leverage the trained boundary predictor from our SigLIP2 experiment on LLaVA. We ablate our experiment in two distinct ways: train a boundary predictor from scratch (i.e., without initialization from SigLIP2 checkpoint); use the trained boundary predictor but skip continued finetuning. \autoref{tab:qwen3vl_ablation} shows that both ablations (w/o init and w/o train) lead to degraded performance, highlighting the necessity of using the existing trained boundary predictor and continued finetuning.

\subsection{Boundary Analysis and Evaluation}
\begin{figure}[ht]
    
    \centering
    \includegraphics[width=1.0\linewidth]{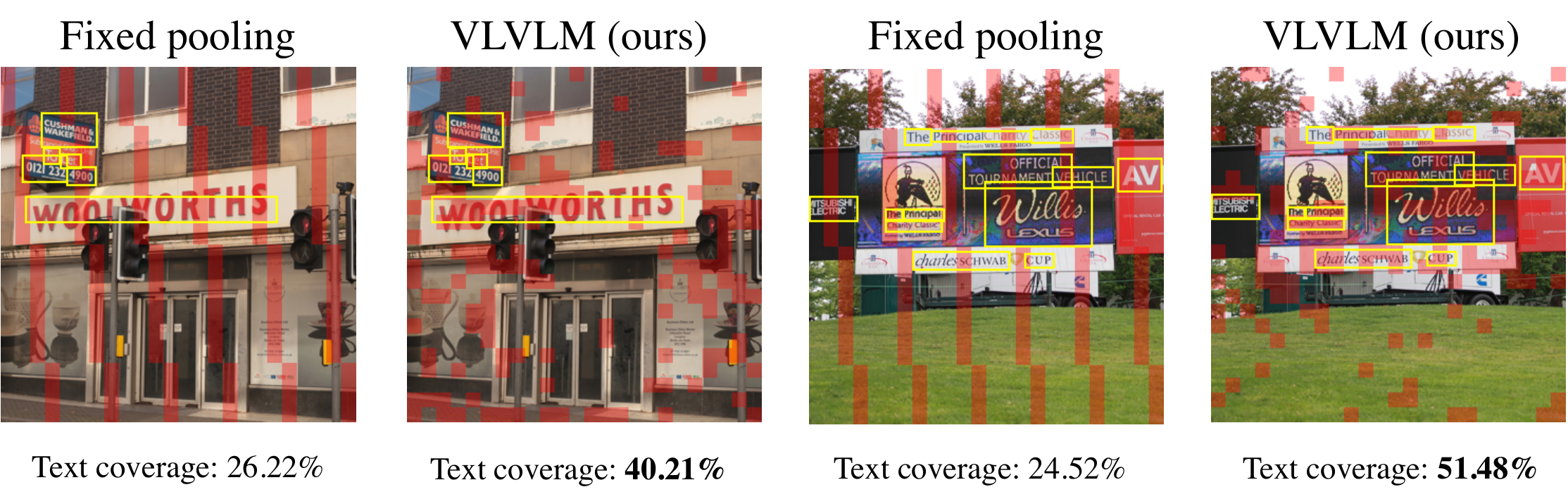}
    
    \caption{\methodname reaches significantly higher text coverage compared to fixed pooling. We mark \textit{boundary tokens} with red squares for both fixed pooling and \methodname to illustrate how each method partitions the image.}    \label{fig:overlap_example}
\end{figure}

To understand the quality of the predicted boundaries, we first quantitatively measure how much text within the images is ``covered'' by the boundaries (see \autoref{fig:overlap_example} and \autoref{tab:overlap_eval}). We also ablate the boundary predictor MLP architecture and test alternative methods (see \autoref{fig:hnet_ablation}). In \Sref{sec:additional_boundary_eval} of supplementary material, we provide additional boundary evaluation and validation, including reconstruction quality after masking non-boundary tokens (\autoref{fig:recon}), alignment with CLS-token attention (\autoref{fig:CLS}), and  qualitative analyses of failure modes of \methodname (\autoref{fig:failure_mode}).

\paragraph{Quantitative Evaluation of Predicted Boundaries.} 
To quantitatively evaluate the boundaries discovered by \methodname, we measure how much text is ``covered'' by the predicted boundaries and compare it to those identified with fixed pooling and PruneSID. 
We first use a pretrained CRAFT model~\citep{CRAFT}, which achieves more than 95\% accuracy on ICDAR13~\citep{ICDAR13}, to pinpoint text regions in images in the form of bounding boxes in pixel space. We then compute how much of the bounding box region and boundaries from \methodname overlap, i.e., what percentage of text is covered by boundaries. \autoref{fig:overlap_example} shows example images highlighting text predicted by the craft model in bounding boxes along with the two metrics for \methodname and fixed-pooling. \autoref{tab:overlap_eval} reports average text coverage across five text-intensive benchmarks. Our method reaches much higher average text coverage\footnote{All improvements against fixed pooling are proven to be statistically significant via Paired \texttt{t-test} with p-value $< 0.05$.} than fixed pooling. Even though PruneSID reaches the same and sometimes even better text coverage, its task performance on text-intensive benchmarks suffers due to not training the language model itself.

\begin{table}[ht]
    \centering
    \caption{Average Text Coverage (\%) for all five OCR benchmarks.}
    \adjustbox{width=1.0\linewidth}{
    \begin{tabular}{ccccccc}
        \toprule
        \textbf{\thead{Method}} & \textbf{\thead{Comp.}} & \textbf{\thead{TextVQA}} & \textbf{\thead{OCRBench}} & \textbf{\thead{OCRBenchv2}} & \textbf{\thead{DocVQA}} & \textbf{\thead{ChartQAPro}} \\
        \midrule
        PruneSID & $4\times$ & \underline{44.14\%} & \textbf{34.85\%} & \underline{36.74\%} & \textbf{39.93\%} & \textbf{42.22\%} \\
        Fixed & $4\times$ & 25.32\% & 25.06\% & 25.01\% & 24.77\% & 25.48\% \\
        \textbf{\methodname} & $4\times$ & \textbf{44.22\%} & \underline{31.53\%} & \textbf{36.86\%} & \underline{33.12\%} & \underline{41.02\%} \\
        \hdashline
        PruneSID & $8\times$ & \underline{30.33\%} & \textbf{21.87\%} & \textbf{22.85\%} & \textbf{28.01\%} & \textbf{28.24\%} \\
        Fixed & $8\times$ & 12.64\% & 12.53\% & 12.65\% & 12.44\% & 13.04\% \\
        \textbf{\methodname} & $8\times$ & \textbf{32.41\%} & \underline{16.87\%} & \underline{17.10\%} & \underline{15.86\%} & \underline{20.92\%}  \\
        \hdashline
        PruneSID & $10\times$ & \underline{25.88\%} & \textbf{18.31\%} & \textbf{19.64\%} & \textbf{23.83\%} & \textbf{24.68\%} \\
        Fixed & $10\times$ & 9.73\% & 9.62\% & 9.78\% & 9.75\% & 9.80\% \\
        \textbf{\methodname} & $10\times$ & \textbf{28.51\%} & \underline{15.11\%} & 14.63\% & \underline{14.59\%} & \underline{19.87\%}  \\
        \bottomrule
    \end{tabular}}    
    \label{tab:overlap_eval}
\end{table}

\begin{figure}[ht]
    \centering
    \includegraphics[width=0.9\linewidth]{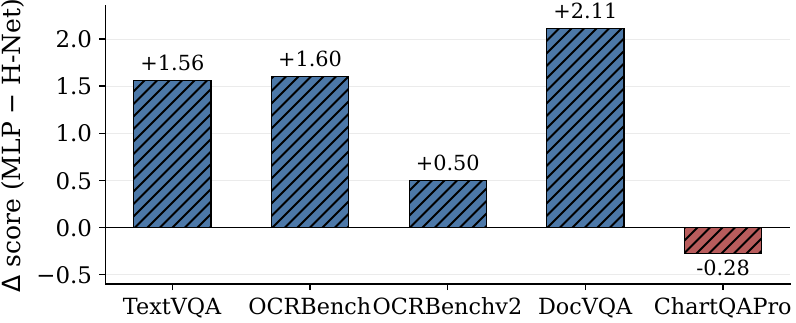}
     \caption{Quantitative comparison with H-Net predictor.}
     \label{fig:hnet_performance}
\end{figure}

\paragraph{Impact of Boundary Predictor Architecture.} In our proposed method, the boundary predictor is implemented as a lightweight 2-layer MLP. Other strategies for boundary prediction have also been explored, primarily to tokenize text. For instance, H-Net~\citep{hnet} relies on adjacent tokens' cosine similarity: the less similar two tokens are, the higher the probability that a boundary is placed between them. \autoref{fig:hnet_performance} confirm that the H-Net strategy leads to overall inferior performance, particularly on OCR benchmarks. As illustrated in \autoref{fig:hnet_ablation}, our MLP-based boundary predictor produces more confident decisions and yields boundaries that better align with semantic structure compared to H-Net.

\begin{figure}[ht]
    \centering
    \includegraphics[width=1.0\linewidth]{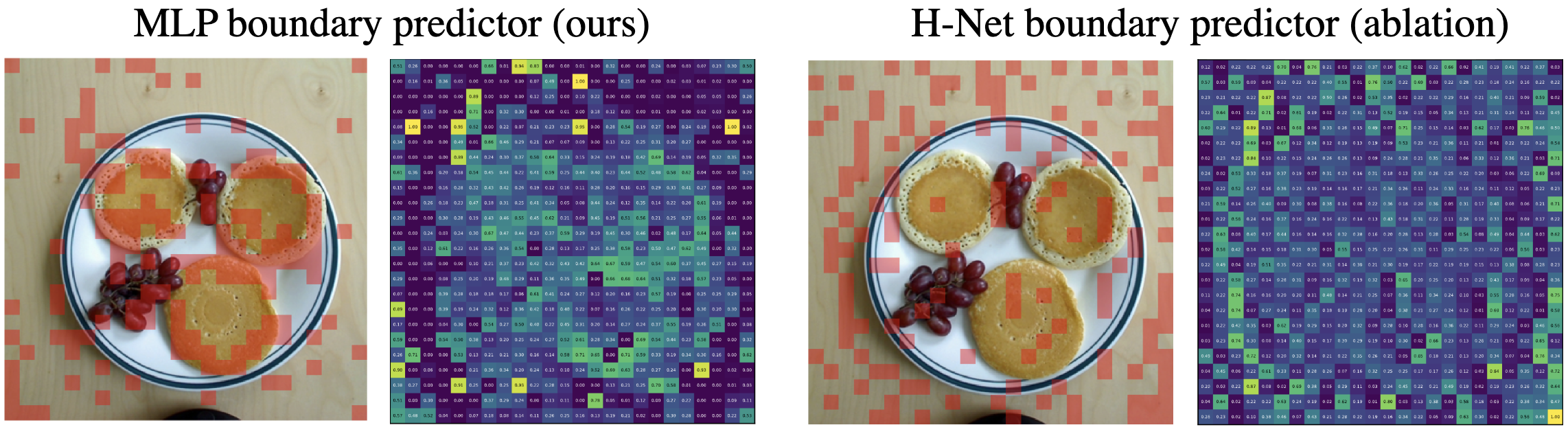}
    \caption{Our MLP-based boundary predictor produces more semantically aligned boundaries and outperforms the H-Net strategy on OCR benchmarks.}
    \label{fig:hnet_ablation}
\end{figure}

\subsection{Comparison With More Baselines}
\label{sec:more_baselines}
\paragraph{Comparison with CDPruner.} We also compare our \methodname with CDPruner~\citep{CDPruner}, another prompt-aware training-free visual token compression method that uses determinant point process (DPP) to select important yet diverse image tokens. We find that even though CDPruner is able to outperform our proposed \methodname in the original LLaVA experiments (\autoref{tab:CDPruner_llava}), when switching the image encoder from CLIP to SigLIP2, which is a much stronger and more recent vision encoder model, \methodname can outperform CDPruner up to 6\% (\autoref{tab:CDPruner_siglip}). Since Qwen3VL also uses SigLIP2 encoder, we extend our evaluation to Qwen3VL in \autoref{tab:CDPruner_qwen3vl} and \methodname can surpass CDPruner by more than 2\% on average. Moreover, in terms of End-to-End (E2E) prefill latency (i.e., the total latency of visual encoding and LLM prefill), \methodname achieves 1.22$\times$ speedup whereas CDPruner is actually worse than the uncompressed Qwen3VL baseline (0.52$\times$ ``speedup''). In addition, we run inference profile for Qwen3VL-8B model\footnote{Our method \methodname is neither trained nor initialized; it is only used to run dummy inference for latency measurement.}. We observe that CDPruner still leads to substantial slowdown, while \methodname achieves further latency improvement up to 1.4$\times$.Therefore, CDPruner is \textit{less practical} in modern VLMs where native high-resolution images are very common.

\begin{table}[ht]
    \centering
    
    \caption{Comparing CDPruner on LLaVA 1.5 7B. Avg. Ret. indicates average retention in performance across tasks compared with the uncompressed baseline.}
    \label{tab:CDPruner_llava}
    \adjustbox{width=1.0\linewidth}{
    \begin{tabular}{ccccccccc}
        \toprule
        \textbf{\thead{Model}} & \textbf{\thead{TextVQA}} & \textbf{\thead{OCRBench}} & \textbf{\thead{OCRBenchv2}} & \textbf{\thead{DocVQA}} & \textbf{\thead{ChartQAPro}} & \textbf{\thead{Avg. Ret.\\(OCR)}} & \textbf{\thead{TFLOPs}}\\
        \midrule
        \rowcolor{gray!20}\multicolumn{8}{c}{upper bound (keep 576/576 tokens out of the image encoder)} \\
        LLaVA-1.5-7B & 58.16 & 18.5 & 23.8 & 25.61 & 12.04 & 100\% & 8.89 \\
        \rowcolor{gray!20}\multicolumn{8}{c}{$4\times$ compression (keep 144/576 tokens out of image encoder)} \\    
        \cellcolor{cyan!10}CDPruner & \textbf{56.39} & 16.2 & 19.8 & \textbf{22.52} & \textbf{11.12} & \textbf{89.60\%} & 3.20 \\        
        \cellcolor{orange!10}\textbf{\methodname} & 55.84 & \textbf{16.5} & \textbf{20.9} & 20.39 & 10.91 & 88.65\% & 3.18 \\
        \rowcolor{gray!20}\multicolumn{8}{c}{$8\times$ compression (keep 72/576 tokens out of the image encoder)} \\
        \cellcolor{cyan!10}CDPruner & \textbf{55.48} & 15.0 & \textbf{20.4} & \textbf{19.42} & \textbf{11.60} & \textbf{86.87\%} & 2.25 \\       
        \cellcolor{orange!10}\textbf{\methodname} & 55.05 & \textbf{15.6} & 20.1 & 17.59 & 10.94 & 84.59\% & 2.23 \\
        
        \bottomrule
    \end{tabular}}    
\end{table}

\begin{table}[ht]
    \centering 
    \caption{Comparing CDPruner on LLaVA 1.5 7B with SigLIP2 image encoder.}
    \adjustbox{width=1.0\linewidth}{
    \begin{tabular}{ccccccccc}
        \toprule
        \textbf{\thead{Model}} & \textbf{\thead{TextVQA}} & \textbf{\thead{OCRBench}} & \textbf{\thead{OCRBenchv2}} & \textbf{\thead{DocVQA}} & \textbf{\thead{ChartQAPro}} & \textbf{\thead{Avg. Ret.\\(OCR)}} & \textbf{\thead{TFLOPs}} \\
        \midrule

        \rowcolor{gray!20}\multicolumn{8}{c}{upper bound (keep 576/576 tokens out of the image encoder)} \\
        SigLIP2 ViT & 60.47 & 36.2 & 36.9 & 28.13 & 11.70 & 100\% & 8.89 \\
        \rowcolor{gray!20}\multicolumn{8}{c}{$4\times$ compression (keep 144/576 tokens out of image encoder)} \\
        \cellcolor{cyan!10}CDPruner & \textbf{58.64} & 30.3 & 24.9 & 19.89 & \textbf{11.15} & 82.83\% & 3.20 \\
        \cellcolor{orange!10}\textbf{\methodname} & 57.88 & \textbf{31.1} & \textbf{32.5} & \textbf{20.71} & 11.12 & \cellcolor{green!10}\textbf{87.67\%} & 3.18 \\
        
        \rowcolor{gray!20}\multicolumn{8}{c}{$8\times$ compression (keep 72/576 tokens out of the image encoder)} \\    
        \cellcolor{cyan!10}CDPruner & \textbf{57.32} & 28.0 & 29.4 & 16.63 & 10.43 & 80.02\% & 2.25 \\
        \cellcolor{orange!10}\textbf{\methodname} & 56.72 & \textbf{31.1} & \textbf{32.2} & \textbf{20.54} & \textbf{10.81} & \cellcolor{green!10}\textbf{86.47\%} & 2.23 \\       
        

        \bottomrule
    \end{tabular}}
    \label{tab:CDPruner_siglip}
\end{table}

\begin{table}[ht]
    \centering
    
    \caption{Comparing CDPruner on continued finetuning on Qwen3VL on both performance and E2E prefill latency. \textcolor{red}{Red} and \textcolor{Green}{Green} indicate latency slowdown and speedup, respectively.}    
    \adjustbox{width=1.0\linewidth}{
    \begin{tabular}{cccccc}
        \toprule
        \textbf{\thead{Model}} & \textbf{\thead{TextVQA}} & \textbf{\thead{OCRBench}} & \textbf{\thead{OCRBenchv2}} & \textbf{\thead{ChartQAPro}} & \textbf{\thead{Avg. Ret.}}  \\
        \midrule
        \multicolumn{2}{c}{\textit{Performance}} \\
        \rowcolor{gray!20}\multicolumn{6}{c}{upper bound} \\
        Qwen3VL-4B & 77.99 & \textbf{85.5} & \textbf{68.4} & 26.57 & -- \\
        +SFT@ 65K & \textbf{81.49} & 83.9 & 67.2 & \textbf{27.89} & 100\% \\
        \rowcolor{gray!20}\multicolumn{6}{c}{\textit{Additional} $4\times$ compression} \\
        \cellcolor{cyan!10}CDPruner & 73.15 & 51.8 & 49.1 & 18.98 & 73.16\% \\        
        \cellcolor{orange!10}\textbf{\methodname}@65K & \textbf{76.20} & \textbf{54.6} & \textbf{51.2} & \textbf{19.08} & \cellcolor{green!10}\textbf{75.80\%} \\ 
        \midrule
        \multicolumn{2}{c}{\textit{E2E prefill Latency}} \\
        \rowcolor{gray!20}\multicolumn{6}{c}{upper bound} \\
        Qwen3VL-4B & 104.41 & 180.80 & 149.47 & 266.48 & 1.00$\times$ \\
        \rowcolor{gray!20}\multicolumn{6}{c}{\textit{Additional} $4\times$ compression} \\
        \cellcolor{cyan!10}CDPruner & \textcolor{red}{265.00} & \textcolor{red}{310.20} & \textcolor{red}{310.19} & \textcolor{red}{418.03} & 0.52$\times$ \\
        \cellcolor{orange!10}\textbf{\methodname}@65K & \textcolor{Green}{93.27} & \textcolor{Green}{152.76} & \textcolor{Green}{120.81} & \textcolor{Green}{200.17} & \cellcolor{green!10}\textbf{1.22$\times$} \\

        \hdashline
        \rowcolor{gray!20}\multicolumn{6}{c}{upper bound} \\
        Qwen3VL-8B & 148.53 & 253.11 & 244.56 & 384.86 & 1.00$\times$ \\
        \rowcolor{gray!20}\multicolumn{6}{c}{\textit{Additional} $4\times$ compression} \\
        \cellcolor{cyan!10}CDPruner & \textcolor{red}{380.71} & \textcolor{red}{420.85} & \textcolor{red}{557.43} & \textcolor{red}{508.95} & 0.55$\times$ \\
        \cellcolor{orange!10}\textbf{\methodname}@65K & \textcolor{Green}{103.03} & \textcolor{Green}{195.73} & \textcolor{Green}{179.83} & \textcolor{Green}{275.27} & \cellcolor{green!10}\textbf{1.37$\times$} \\
        \bottomrule
    \end{tabular}}
    
    \label{tab:CDPruner_qwen3vl}
\end{table}

\paragraph{Comparison with TokenPacker.} We also compare our \methodname with another training-based baseline, TokenPacker~\citep{li2024tokenpackerefficientvisualprojector}. Note that unlike our \methodname, TokenPacker is inflexible: it does not support any arbitrary compression ratio because it operates on a square-sized fixed window with cross attention on image features from intermediate vision encoder layers. Therefore, we compare under both $4\times$ (i.e., $2\times2$) and $9\times$ (i.e., $3\times3$) compression. For $9\times$ compression, we use $8\times$ trained checkpoint for \methodname to evaluate on $9\times$ to match the same inference budget while avoiding retraining. In \autoref{tab:TokenPacker} and \autoref{tab:packer_mmeRW}, we observe that \methodname outperforms TokenPacker on average, especially under $9\times$ compression and demonstrate substantial improvement on high-resolution benchmark (MME-realworld).
\begin{table}[ht]
    \centering
    
    \caption{Comparing TokenPacker on LLaVA 1.5 7B. Avg. Ret. indicates average retention in performance across tasks compared with the uncompressed baseline.}
    \label{tab:TokenPacker}
    \adjustbox{width=1.0\linewidth}{
    \begin{tabular}{cccccccccc}
        \toprule
        \textbf{\thead{Model}} & \textbf{\thead{TextVQA}} & \textbf{\thead{OCRBench}} & \textbf{\thead{OCRBenchv2}} & \textbf{\thead{DocVQA}} & \textbf{\thead{ChartQAPro}} & \textbf{\thead{MME-RW}}& \textbf{\thead{Avg. Ret.}} & \textbf{\thead{TFLOPs}}\\
        \midrule
        \textit{Original LLaVA} \\
        \rowcolor{gray!20}\multicolumn{9}{c}{upper bound (keep 576/576 tokens out of the image encoder)} \\
        LLaVA-1.5-7B & 58.16 & 18.5 & 23.8 & 25.61 & 12.04 & 28.09 & 100\% & 8.89 \\
        \rowcolor{gray!20}\multicolumn{9}{c}{$4\times$ compression (keep 144/576 tokens out of image encoder)} \\       
        \cellcolor{orange!10}TokenPacker & 55.23 & \textbf{16.8} & \textbf{22.1} & 19.77 & 9.02 & 26.37 & 87.44\% & 3.18 \\
        \cellcolor{orange!10}\textbf{\methodname} & \textbf{55.84} & 16.5 & 20.9 & \textbf{20.39} & \textbf{10.91} & \textbf{30.77} & \cellcolor{green!10}\textbf{92.13\%} & 3.18 \\
        \rowcolor{gray!20}\multicolumn{9}{c}{$9\times$ compression (keep 64/576 tokens out of image encoder)} \\ 
        \cellcolor{orange!10}TokenPacker & 53.25 & \textbf{15.1} & \textbf{20.6} & 16.78 & 9.63 & 26.42 & 83.22\% & 2.23 \\        
        \cellcolor{orange!10}\textbf{\methodname} & \textbf{54.77} & \textbf{15.1} & 20.4 & \textbf{17.42} & \textbf{10.90} & \textbf{30.40} & \cellcolor{green!10}\textbf{88.05\%} & 2.23 \\
        \midrule
        \textit{Siglip LLaVA} \\
        \rowcolor{gray!20}\multicolumn{9}{c}{upper bound (keep 576/576 tokens out of the image encoder)} \\

        SigLIP2 ViT & 60.47 & 36.2 & 36.9 & 28.13 & 11.70 & 30.62 & 100\% & 8.89 \\
        \rowcolor{gray!20}\multicolumn{9}{c}{$4\times$ compression (keep 144/576 tokens out of image encoder)} \\
        \cellcolor{orange!10}TokenPacker & 57.03 & 31.0 & \textbf{33.1} & \textbf{21.48} & 9.45 & 26.69 & 85.66\% & 3.18 \\
        \cellcolor{orange!10}\textbf{\methodname} & \textbf{57.88} & \textbf{31.1} & 32.5 & 20.71 & \textbf{11.12} & \textbf{30.51} & \cellcolor{green!10}\textbf{89.67\%} & 3.18 \\ 
        \bottomrule
    \end{tabular}}    
\end{table}

\begin{table}[ht]
    \centering
    
    \caption{Detailed comparison with TokenPacker on MME-RealWorld.}
    
    \adjustbox{width=1.0\linewidth}{
    \begin{tabular}{ccccccccc}
        \toprule
        \textbf{\thead{Model}} & \textbf{\thead{monitoring}} & \textbf{\thead{OCR}} & \textbf{\thead{Diagram \\and Table}} & \textbf{\thead{Autonomous \\Driving}} & \textbf{\thead{Remote \\Sensing}} & \textbf{\thead{Overall}} & \textbf{\thead{Avg. Ret.}}  \\
        \midrule
        \textit{Original LLaVA} \\
        \rowcolor{gray!20}\multicolumn{8}{c}{upper bound} \\
        LLaVA & 19.22 & 43.62 & 20.21 & 26.89 & 22.74 & 28.09 & 100\% \\
        \rowcolor{gray!20}\multicolumn{8}{c}{$4\times$ compression} \\
        \cellcolor{orange!10}TokenPacker & 19.08 & 38.14 & 20.08 & 26.04 & 22.04 & 26.37 & 93.88\% \\
        
        \cellcolor{orange!10}\textbf{\methodname} & \textbf{20.26} & \textbf{48.24} & \textbf{21.79} & \textbf{27.49} & \textbf{26.86} & \textbf{30.77} & \cellcolor{green!10}\textbf{109.54\%} \\
        \rowcolor{gray!20}\multicolumn{8}{c}{$9\times$ compression} \\
        \cellcolor{orange!10}TokenPacker & 19.08 &  38.31 & 20.08 & 26.04 & 22.04 & 26.42 & 94.05\% \\
        \cellcolor{orange!10}\textbf{\methodname} &  \textbf{21.86} & \textbf{46.76} & \textbf{21.42} & \textbf{27.05} & \textbf{26.62} & \textbf{30.40} & \cellcolor{green!10}\textbf{108.22\%} \\
        \midrule
        \textit{Siglip2 LLaVA} \\
        \rowcolor{gray!20}\multicolumn{8}{c}{upper bound} \\
        Siglip2 & 21.31 & 48.38 & 21.13 & 27.38 & 25.76 & 30.62 & 100\% \\

        \rowcolor{gray!20}\multicolumn{8}{c}{$4\times$ compression} \\
        \cellcolor{orange!10}TokenPacker & 19.08 & 39.27 & 20.12 & 26.04 & 22.04 & 26.69 & 86.88\% \\
        \cellcolor{orange!10}\textbf{\methodname} & \textbf{20.77} & \textbf{47.61} & \textbf{21.83} & \textbf{27.24} & \textbf{25.76} & \textbf{30.51} & \cellcolor{green!10}\textbf{99.64\%} \\        
        \bottomrule
    \end{tabular}}    
    \label{tab:packer_mmeRW}
\end{table}

\section{Discussion}
\label{sec:discussion}
\begin{figure}[ht]
    \centering
    \includegraphics[width=1.0\linewidth]{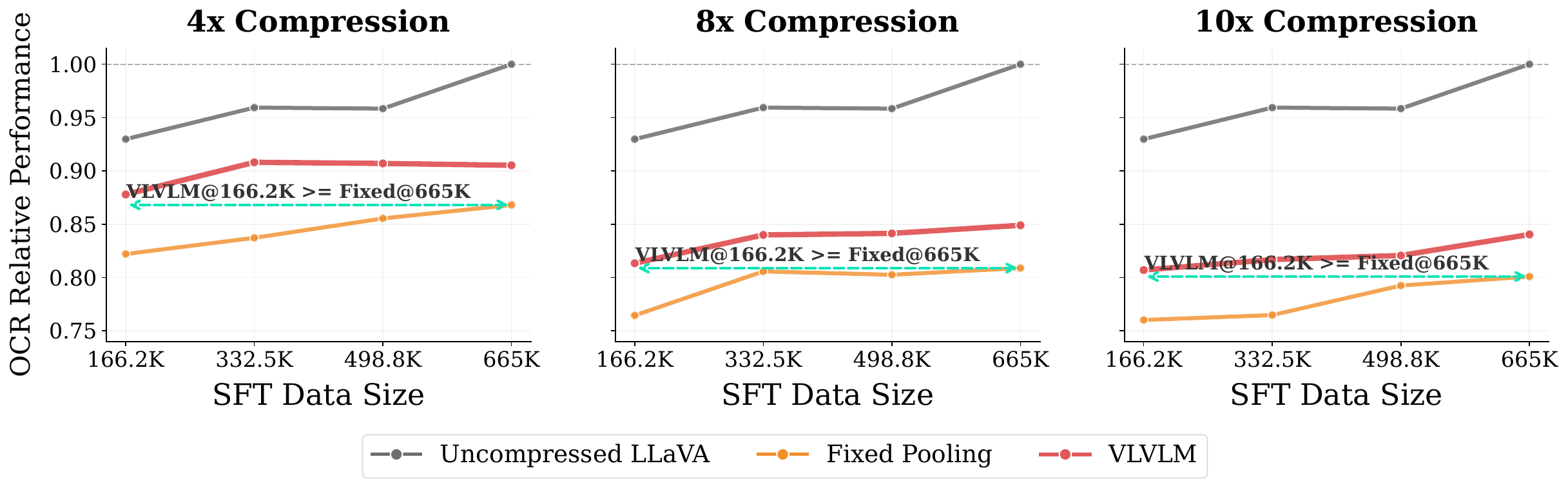}
    
    \caption{\methodname performance with different data budgets. Our method outperforms fixed pooling at every single data size and is more data-efficient.}
    
    \label{fig:scaling}
\end{figure}
\paragraph{Can We Train with Fewer Samples?} 
To understand the impact of finetuning data size, we train \methodname models with 25\%, 50\%, and 75\% of the 665K SFT samples  (see \autoref{fig:scaling}). Compared to fixed pooling,\methodname outperforms under every data budget. Crucially, our approach is more \textit{data efficient}: \methodname achieves the same level of performance retention while using only 25\% of the data required by fixed pooling (\methodname @ 166.2K v.s. fixed 665K). Also, at higher compression rates (8 and 10$\times$), \methodname's performance continues to increase with more data, indicating that more finetuning data may lead to further performance improvements.

\begin{figure}[ht]
    \centering
    \includegraphics[width=1.0\linewidth]{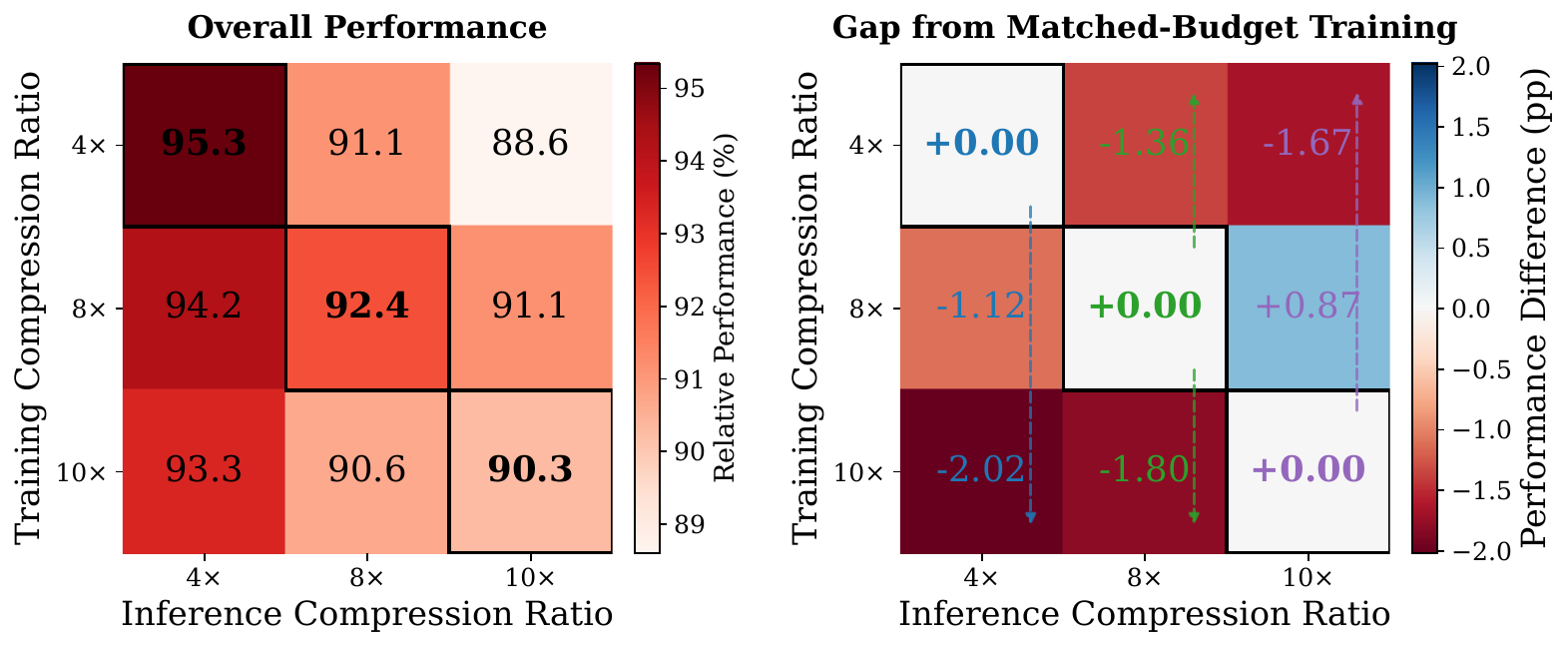}
    
    \caption{\methodname supports changing the compression budget at inference with minimal change in task performance.}
     \label{fig:generalization}
\end{figure}

\paragraph{``You Only Train it Once''.} 
We test the model's behavior when the compression ratio at inference does not match that of training. As shown in \autoref{fig:generalization}, on the left, we show the performance of \methodname relative to the original LLaVA model; on the right, we illustrate the performance gap from matched-budget training. We observe at most 2\% average performance drop in cases of compression ratio mismatch, highlighting its  potential of simply \emph{training the model once} and applying it to any arbitrary compression ratio at inference time. 
More importantly, owing to negligible performance drop, we can train a model much faster by using a more aggressive compression (e.g., $8\times$ or $10\times$), and use a more moderate compression (e.g., $4\times$ or even $2\times$) at inference time to reach better performance if desired. The raw benchmark evaluation results are provided at \autoref{tab:generalization} in the supplementary material.

\paragraph{Combining with LLM-Stage Compression.} \methodname operates at the visual encoder stage. Prior work has also explored VLM compression at the LLM-stage. We investigate if they can be combined. We test  PyramidDrop~\citep{xing2025pyramiddropacceleratinglargevisionlanguage}, which progressively drops image tokens in LLM layers. We compare \methodname at $8\times$ with \methodname at $4\times$ combined with PyramidDrop at $2\times$. This comparison makes sure the same number of image tokens are retained in the prefill stage. \autoref{tab:combine_llm} shows that under a slightly increased TFLOPs (since LLM-stage compression is ``late'' compared to encoder-stage compression), combining \methodname and PyramidDrop can even lead to stronger performance.
\begin{table}[ht]
    \centering
    \caption{\methodname (encoder-stage compression) combined with  PyramidDrop~\citep{xing2025pyramiddropacceleratinglargevisionlanguage} (LLM-stage compression). Results shown at 8$\times$ compression.}
    
    \adjustbox{width=1.0\linewidth}{
    \begin{tabular}{cccccccc}
        \toprule
        \textbf{\thead{Model}} & \textbf{\thead{TFLOPs.}} & \textbf{\thead{MME}} & \textbf{\thead{TextVQA}} & \textbf{\thead{OCRBench}} & \textbf{\thead{OCRBenchv2}} & \textbf{\thead{DocVQA}} & \textbf{\thead{ChartQAPro}} \\
        \midrule
        \makecell{w/o Pdrop} & 2.23 & 1352.07 & 55.05 & 15.6 & 20.1 & 17.59 & \textbf{10.94} \\ 
        \makecell{w/ Pdrop} & 2.60 & \textbf{1379.60} & \textbf{55.95} & \textbf{16.0} & \textbf{20.7} & \textbf{19.94} & 10.66 \\
        \midrule
    \end{tabular}}    
    \label{tab:combine_llm}
\end{table}

\section{Related Work}
\paragraph{Visual Token Compression.} Early work in this direction focused on compressing within vision transformers for vision-only tasks like image classification. For instance, EViT~\citep{EViT} and ToME~\citep{ToMe} leverage attention and similarity measures to reduce redundant tokens. The major computational bottleneck in VLMs is the language model (owing to its larger size), not the vision encoder. Since training VLMs can be expensive, most work on improving VLM efficiency has focused on approaches which can be applied at inference. Many of the training-free approaches exploit various attention patterns to select ``important'' image tokens, that serve as centroids around which other tokens are clustered and merged  \citep{prumerge,hu2026illavaimageworthfewer,zhu2026hawkheadimportanceawarevisual, yang2026visionziplongerbetternecessary, zhang2025textvisualattentionexploitingvisual, arif2024hiredattentionguidedtokendropping}. In addition to inferior performance on text-rich visual tasks (as we show in our experiments), reliance on attention patterns can make these methods incompatible or less compatible with efficient attention implementations \citep[FlashAttention,][]{flashattention}. Other training free approaches that avoid using attention patterns have also been explored \citep{fang2026pruneredundancypreserveessence,ApET,wang-etal-2025-seeing,SCoRe,scope,G-Prune,alvar2025divprunediversitybasedvisualtoken,lu2026lrcplowrankcompressibilityguided,kim2026zooprunetrainingfreetokenpruning,chen2026otprunedistributionalignedvisualtoken}.
Compressing the visual modality in isolation can create a representation mismatch with the language model affecting VLM performance (as we show in \Sref{sec:results}): therefore, recent works have also investigated leveraging the text prompt to guide the image compression process \citep{sparsevlm,visiontrim,CDPruner,cai2025flashvlmtextguidedvisualtoken,he2026qcprunerqueryconditionedpopulationcoverage,dong2026mmtokmultimodalcoveragemaximization}. We also include a simple yet effective prompt-aware variant of our method \methodname in \Sref{sec:vlvlm_plus} the supplementary material and it leads to further improvement in performance (\autoref{tab:VLVLM_plus_plus}).

Training-based compression has also gained traction in recent work. \citet{bai2025qwen3vltechnicalreport,wang2025internvl35advancingopensourcemultimodal,marafioti2025smolvlmredefiningsmallefficient} ``merge'' fixed 2$\times$2 group of patches. Perceiver resampler has been employed in many VLMs \citep{li2023blip2bootstrappinglanguageimagepretraining,grattafiori2024llama3herdmodels} to aggregate features in a fixed number of learned latent tokens. \citet{li2024tokenpackerefficientvisualprojector} takes a fixed-sized window and employs cross attention upon image features from intermediate ViT layers. These approaches fix either patch groupings or output token counts; our method instead sets a compression target and learns variable length groups whose boundaries adapt to image content. A more recent work closely related to us is LearnPruner \citep{takezoe2026learnprunerrethinkingattentionbasedtoken,chen2026otprunedistributionalignedvisualtoken}, which trains a learnable pruning module to removes redundant vision tokens. However, unlike \methodname, it does not train the LLM directly, so the training–inference mismatch remains unresolved.

Multiple works~\citep{chen2024imageworth12tokens,liu2024multistagevisiontokendropping,wen2025stoplookingimportanttokens,xing2025pyramiddropacceleratinglargevisionlanguage,11093977,huang2025dynamicllavaefficientmultimodallarge,li2025transprunetokentransitionpruning} also propose to compress image tokens within the LLM layers, leaving early layers processing longer sequences and resulting in less efficiency gains. Our \methodname compresses tokens before the first LLM layer through a lightweight predictor, with linear cost in the number of patches. This allows \emph{all LLM layers} to process the compressed sequence. We also show that \methodname can be combined with these methods (see \autoref{tab:combine_llm} in \Sref{sec:discussion}).

\paragraph{Adaptive Tokenization across Modalities.} Our work takes inspiration from adaptive tokenization in other modalities such as text and audio. For language modeling, multiple works~\citep{DTP,hnet,pagnoni2024bytelatenttransformerpatches} propose a boundary predictor to dynamically decide where to merge byte-level representations. Many follow-up works~\citep{owodunni2026flexitokensflexibletokenizationevolving, ahia2024magnetimprovingmultilingualfairness} also investigate approaches of learning flexible and adaptive compression rates. To improve efficiency of encoding audio samples, which can be extremely long and contain redundant information and noise, both fixed and adaptive compression techniques have been explored~\citep{zhang2025unlockingtemporalflexibilityneural,zheng2025saylessvariableframeratespeech,dellalibera2026fixedframesdynamiccharacteraligned}. We adopt these ideas to multimodal settings with the following two key modifications. First, we apply the boundary predictor \emph{after} the entire vision encoder. Second, during inference, we select a subset of boundaries based on their probabilities allowing us to select different compression rates as desired (see \autoref{fig:generalization}). We provide detailed novelty and contribution explanation in \Sref{sec:novelty_contribution} of the supplementary material.

\section{Conclusion}
We propose \methodname, a post-training approach to train efficient VLMs, that dynamically chunks image tokens using a lightweight boundary predictor before feeding them to the LLM. Empirical evaluations, with multiple vision encoders as well as LLM backbones and sizes, show that our method outperforms strong training-free and training-based approaches at multiple compression rates, especially on visual tasks which require preserving finer-grained details such text. The simplicity of our approach makes it easy to integrate into existing VLM architectures, motivating future work on larger models, higher-resolution images, and video understanding.

\section*{LLM Usage Statement}
We take full responsibility for all submitted content, regardless of any LLM or AI-tool use. We did not give the full manuscript, or major parts of it, to an LLM provider to obtain reviewer-style feedback. We used AI to assist with writing and editing a small portion of text (language, restructuring, drafting prose). We did not use AI for preparing ``Related work and citations'' at all. We used AI for preparing a small amount of code and implementation. We did not use AI for preparing ``Experiments: design, execution, analysis of results'' at all. We used AI to write code for preparing ``Figures, diagrams, visual material''. We used AI to assist some synthetic data in our motivating example experiments. We did not use AI for preparing ``Research ideas, hypotheses, claims or conclusions'' at all.

\newpage
{
    \small
    \bibliographystyle{ieeenat_fullname}
    \bibliography{main}
}
\clearpage
\appendix
\setcounter{page}{1}
\maketitlesupplementary
\startcontents[supplementary]
\printcontents[supplementary]{}{1}{}
\vspace{2pt}
\noindent The supplementary material section is structured as follows. \Sref{sec:novelty_contribution} emphasizes the methodology and engineering novelty of our work and highlights our contributions beyond algorithm and methodology. \Sref{sec:imple_details} presents the implementation details of our experiments, including hyperparameter details, what computing environments have been used, and Qwen3VL experiment implementation. \Sref{sec:pseudocode} shows the core algorithmic design (i.e., token downsampling, training and inference of the boundary predictor) of our approach in the form of pseudocode. \Sref{sec:benchmark_details} introduces all used VQA benchmarks in more details. \Sref{sec:efficiency_details} demonstrates detailed efficiency analyses of our proposed \methodname, spanning tradeoff between FLOPs and performance, reduced memory usage, LLM prefill latency across model architectures and input resolutions, and compatibility with flash attention. \Sref{sec:coarse_grained} provides detailed coarse-grained benchmark-level results spanning all experiments. \Sref{sec:additional_boundary_eval} illustrates a variety of alternative boundary evaluation methods and common failure modes. In \Sref{sec:vlvlm_plus}, we propose a prompt-aware variant of our \methodname (i.e., \methodname++), which further improves the performance. Additional result analyses are presented in \Sref{sec:more_results}, such as the compressibility of VQA benchmarks and the effect of LLM scaling. \Sref{sec:training_dynamics} reveals the training loss dynamics and computes the theoretical minimum boundary loss. We conclude our supplementary material with limitation of our work in \Sref{sec:limitations}.

\section{Novelty and Contribution}
\label{sec:novelty_contribution}
We emphasize the fact that adopting the similar dynamic token pooling idea from NLP (e.g., byte-level LMs) to vision is \textit{not trivial}: in fact, all of our design decisions are made specific to visual compression. We elaborate as follows.

\paragraph{Putting the boundary predictor after the vision encoder instead of within the vision encoder.} First, most of the vision encoders are already pretrained and kept frozen during multimodal instruction tuning. Importantly, our early experiments show that inserting a boundary predictor within the vision encoder severely degrades the performance (e.g., almost 30\% drop on MMBench); Secondly, in modern state-of-the-art VLM architectures such as Qwen3VL, they use DeepStack~\citep{meng2024deepstackdeeplystackingvisual, qwenvl} to stack in image features from shallow layers: a boundary predictor in between layers would lead to shape mismatch. Additionally, the main compute bottleneck in terms of both FLOPs and latency actually stem from LLM layers; saving computation within the vision encoder would only lead to very limited additional efficiency gains.

\paragraph{Using top-K selection during inference.} The original dynamic token pooling work in NLP does not use top-K during inference, where instead it uses the same thresholding approach during its training. That is because the predicted boundary probabilities are quite confident (either close 1s or 0s) and applying thresholding leads to similar compute budget. However, in our early experiments with LLaVA, we find that the predicted boundary probabilities are typically not confident enough; therefore, only top-K selection can guarantee the matched budget when comparing with baselines. We speculate that this may be lie in the attention pattern difference between causal-attention LMs and bidirectional-attention vision encoders. More importantly, using top-K selection can also allow for any arbitrary inference budget, as we have demonstrated in the discussion section ``you only train it once''. This is very valuable since one can just train one VLVLM once, and set any inference budget on the fly. This particular benefit of achieving arbitrary inference budget is never enabled in the dynamic token pooling work and it's only possible when we use top-K selection during inference.

\paragraph{Contribution beyond algorithm and methodology.} Performance-wise, our proposed method is effective to improve VLM's capabilities on text-centric and fine-grained benchmarks, spanning different vision encoders, underlying LLMs, and VLM architectures; Inference efficiency-wise, our VLVLM achieves similar FLOP and latency gains as state-of-the-art baselines and the boundary predictor only introduces, as Table 7 in the appendix shows, 4.2M learned parameters on top of fixed pooling; Data efficiency-wise, as our discussion section ``Can we Train with Fewer Samples?'' illustrates, VLVLM achieves the same level of performance retention while using only 25\% of the data required by fixed pooling (VLVLM @ 166.2K v.s. fixed 665K). Note that all of these contributions are also distinct benefits specific to visual compression.

\section{Implementation Details}
\label{sec:imple_details}
\paragraph{Hyperparameters.} The sampling temperature for the boundary predictor is set to 0.01 for $4\times$ compression to mitigate noise when a moderate number of image tokens are retained, while it's increased to 1.0 for $8\times$ and $10\times$ compression to help explore boundaries more effectively under a more aggressive compression budget. As noted, our finetuning setup largely mirrors the training recipe of LLaVA 1.5. In the initial token-alignment/pretraining phase, where we train only the MLP projectors (plus the boundary predictor in our method), we adopt DeepSpeed ZeRO-2 with an initial learning rate of $1\text{e-}3$ and a cosine schedule. The global batch size is 256, and we apply gradient accumulation over 32 steps to reduce memory usage. This pretraining phase is run for exactly 1 epoch. In the subsequent supervised instruction finetuning phase, where the LLM itself is updated (using either full-parameter finetuning or LoRA), we switch to DeepSpeed ZeRO-3 with an initial learning rate of $2\text{e-}5$ and a cosine scheduler. Here, we use 1 batch per device and accumulate gradients over 128 steps, resulting in a global batch size of 128. This finetuning phase also runs for exactly 1 epoch. In both stages, we set the learning rate warmup ratio to 0.03.

\paragraph{Computing Environments.} We run inference on a single NVIDIA A100-40G GPU. The pretraining is likewise carried out on one A100-40G GPU. For finetuning, we use 4 A100-80G GPUs. We use flash attention~\citep{dao2022flashattentionfastmemoryefficientexact} for all of our training and evaluation experiments.

\paragraph{Synthetic chessboard dataset.} All $336\times336$ synthetic images are partitioned into a $12\times12$ 
black-white checkerboards. We divide each image into four quadrants; then we randomly select one cell within each quadrant to put a randomly sampled character there with contrasting color (e.g., if the cell is black, the character will be white, and vice versa). For each image, we construct exactly four questions asking the model to identify the character in each quadrant, asking: what is the character shown on top-left, top-right, bottom-left, bottom-right region, respectively? In total, we generate 200 images and accordingly 800 evaluation prompts.

\begin{figure}[ht]
    \centering
    \includegraphics[width=1.0\linewidth]{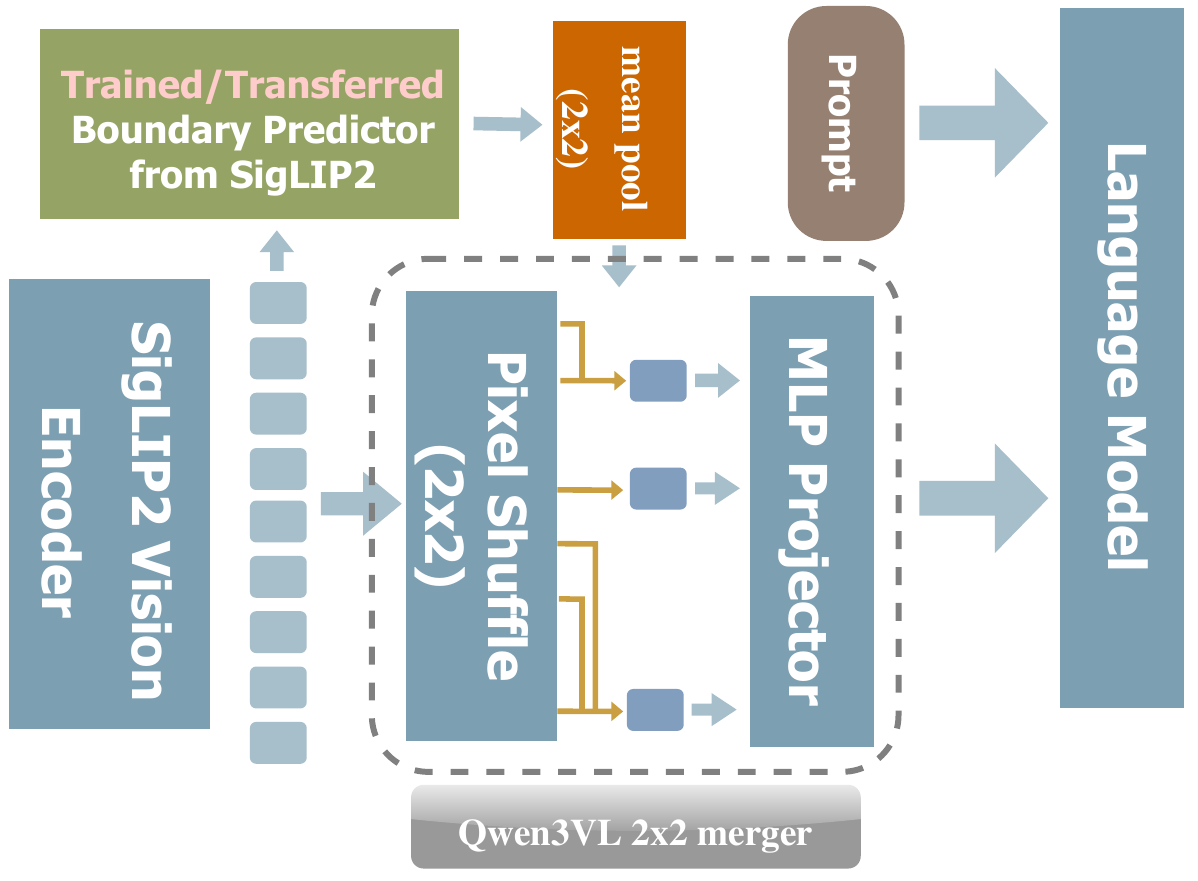}
    \caption{An illustration of Qwen3VL experiment implementation.}
    \label{fig:qwen3vl_pipeline}
\end{figure}

\paragraph{Qwen3VL Experiment Implementation.} As \autoref{fig:qwen3vl_pipeline} demonstrates, In Qwen3VL, after image encoding, every $2\times2$ group of neighboring tokens are shuffled into a single ``mega-token'' (Pixel Shuffle module; we let the transferred boundary predictor assign boundary probabilities to original image tokens before shuffling, and mean pool the boundary probabilities after shuffling, in which ``mega-tokens'' are downsampled before feeding them into the MLP projector. The Pixel Shuffle module and MLP Projector consist of the Qwen3VL $2\times2$ merger.

\section{Algorithm Details}
\label{sec:pseudocode}
In this section, we present the core algorithmic details and relevant pseudocode regarding our proposed boundary predictor. Recall that for each visual representation $z_i$ at position $i$, the boundary predictor predicts a boundary probability $p_i$.  During training, we first sample $\hat{p}_i$ from a Bernoulli distribution defined by $p_i$, which provides a differentiable relaxation of the discrete Bernoulli boundary decisions. Specifically, the sampling step introduces a stochastic random variable $u \sim \mathrm{Uniform}(0, 1)$ as follows:
\begin{equation} 
\label{eq:allocation}
\hat{p}_i = \textrm{sigmoid} \left[ \log \frac{p_i \cdot u}{(1 - p_i) \cdot (1 - u)}^{1/\tau}\right],
\end{equation}
where $u \sim \mathrm{Uniform}(0, 1)$ and $\tau$ represents a temperature hyperparameter. To obtain the exact boundary decisions $b_i \in \{0, 1\}$, we finally apply thresholding on $\hat{p}_i$  
to derive the discrete dynamic boundary sequence: ${b}_i = \mathbb{I}\left[\hat{p}_i > 0.5\right]$. During inference, we select a subset of image tokens with the highest boundary probabilities such that the compression ratio  matches the specified compression budget. \autoref{algo:training_code} describes how boundaries are determined from image features during training.
\begin{algorithm}[ht]
\caption{Boundary Prediction during Training}
\label{algo:training_code}
\begin{algorithmic}[1]
\Require Hidden features $\mathbf{H} \in \mathbb{R}^{L \times B \times D}$,
         sampling temperature $\tau$
\Ensure Soft boundaries $\mathbf{b}^{\mathrm{soft}}$,
        hard boundaries $\mathbf{b}^{\mathrm{hard}}$

\State $\mathbf{z} \gets \textsc{BoundaryPredictor}(\mathbf{H})$
\Comment{$\mathbf{z} \in \mathbb{R}^{B \times L}$}

\State $\mathbf{p} \gets \sigma(\mathbf{z})$
\Comment{$\mathbf{p} \in \mathbb{R}^{B \times L}$}

\State $\mathcal{B} \gets \textsc{RelaxedBernoulli}(\mathbf{p}, \tau)$
\State $\mathbf{b}^{\mathrm{soft}} \gets \mathcal{B}.\textsc{Sample}()$
\Comment{$\mathbf{b}^{\mathrm{soft}} \in \mathbb{R}^{B \times L}$}

\State $\mathbf{b}^{\mathrm{hard}}
    \gets \mathbb{I}\!\left[\mathbf{b}^{\mathrm{soft}} > 0.5\right]$
\Comment{$\mathbf{b}^{\mathrm{hard}} \in \{0,1\}^{B \times L}$}

\State \Return $\mathbf{b}^{\mathrm{soft}}, \mathbf{b}^{\mathrm{hard}}$
\end{algorithmic}
\end{algorithm}
During inference, we replace the Bernoulli sampling procedure with a \texttt{TopK} token selection according to boundary probabilities, as illustrated in \autoref{algo:inference_code}. This modification brings two benefits: first, it guarantees the boundary decisions to be deterministic by removing the sampling procedure; more importantly, \texttt{TopK} selection ensures the compression budget at inference time is equal to other baselines we study. For the terminal boundary, in order to match the exact budget, we actually allow the last segment to be dropped if the very last image token is not being selected as a boundary and it empirically affects little performance. 
\begin{algorithm}[ht]
\caption{Boundary Prediction during Inference}
\label{algo:inference_code}
\begin{algorithmic}[1]
\Require Hidden features $\mathbf{H} \in \mathbb{R}^{L \times B \times D}$,
         compression ratio $\rho$
\Ensure Hard boundaries $\mathbf{b}^{\mathrm{hard}}$

\State $\mathbf{z} \gets \textsc{BoundaryPredictor}(\mathbf{H})$
\Comment{$\mathbf{z} \in \mathbb{R}^{B \times L}$}

\State $\mathbf{p} \gets \sigma(\mathbf{z})$
\Comment{$\mathbf{p} \in \mathbb{R}^{B \times L}$}

\State $K \gets \operatorname{round}(L \cdot \rho)$ \Comment{calculated based on compression ratio}

\State $\mathbf{b}^{\mathrm{hard}}
    \gets \operatorname{TopK}(\mathbf{p}, K)$
\Comment{exactly $K$ selected tokens}

\State \Return $\mathbf{b}^{\mathrm{hard}}$
\end{algorithmic}
\end{algorithm}

In addition, \autoref{algo:downsample} shows how image tokens are being merged given the predicted boundary map. We start with calculating the maximum number of segments in the given batch. Then, we need to derive the segment indices (i.e., to which segment each image token belongs) by computing the cumulative sum from the boundary map.
\begin{algorithm}[ht]
\caption{Downsample Function for Image Token Merging}
\label{algo:downsample}
\begin{algorithmic}[1]
\Require Boundaries $\mathbf{b} \in \mathbb{R}^{B \times L}$,
         hidden features $\mathbf{H} \in \mathbb{R}^{L \times B \times D}$
\Ensure Shortened hidden features $\mathbf{H}' \in \mathbb{R}^{S \times B \times D}$

\State $S \gets \max\left(\sum_{l=1}^{L} \mathbf{b}_{:,l}\right)$
\Comment{maximum number of segments in the batch}

\State $\mathbf{s} \gets \operatorname{detach\_cumsum}(\mathbf{\operatorname{right\_shift}(b)}, \mathrm{dim}=1)$
\Comment{segment indices, $\mathbf{s} \in \mathbb{R}^{B \times L}$}

\State $\mathbf{O}_{b,l,j} \gets\widetilde{\mathbb{I}}[s_{b,l}=j],
    \quad j=0,\ldots,S-1$
\Comment{\textbf{differentiable} one-hot segment assignment}

\State $\mathbf{W} \gets
    \mathbf{O} \,/\, \sum_{l=1}^{L} \mathbf{O}_{:,l,:}$
\Comment{normalized averaging weights}

\State $\mathbf{H}' \gets
    \operatorname{einsum}
    (\texttt{"lbd,bls->sbd"}, \mathbf{H}, \mathbf{W})$
\Comment{$\mathbf{H} \in \mathbb{R}^{L \times B \times D} \rightarrow \mathbf{H}' \in \mathbb{R}^{S \times B \times D}$}
\State \Return $\mathbf{H}'$
\end{algorithmic}
\end{algorithm}

As shown in \autoref{algo:detach_cumsum}, in the cumulative sum operation, in order to reach desired boundary prediction from the boundary predictor, we revise it in a way that we prevent gradients from flowing to unwanted elements. Concretely, we ensure that gradients are preserved only for the \emph{current} element by detaching them from all \emph{preceding} elements. Once we obtain the segment indices for all image tokens, we have to perform one-hot assignment (i.e., building a one-hot vector) to properly assign tokens to segments.
\begin{algorithm}[ht]
\caption{detach\_cumsum}
\label{algo:detach_cumsum}
\begin{algorithmic}[1]
\Require Input $\mathbf{x} \in \mathbb{R}^{B \times L}$
\Ensure Cumulative values $\mathbf{c} \in \mathbb{R}^{B \times L}$

\State $\mathbf{x}_{\mathrm{past}}
    \gets \operatorname{right\_shift}(\mathbf{x})$
\Comment{collect preceding elements}

\State $\mathbf{p} \gets
    \operatorname{stopgrad}
    \left(
        \operatorname{cumsum}
        (\mathbf{x}_{\mathrm{past}}, \mathrm{dim}=1)
    \right)$
\Comment{detach gradients from preceding elements}

\State $\mathbf{c} \gets \mathbf{x} + \mathbf{p}$
\Comment{preserve gradient \emph{only through the current element}}

\State \Return $\mathbf{c}$
\end{algorithmic}
\end{algorithm}
Mathematically, it should be simply applying the indicator function; however, in a practical setting of training the boundary predictor, this non-differentiable operation may kill useful gradients which could have been received within this downsample process. Therefore, we design another helper function in \autoref{algo:diff_indicator}, which takes advantage of ReLU functions to make the one-hot operation actually differentiable.
\begin{algorithm}[ht]
\caption{diff\_indicator (Differentiable Indicator Function)}
\label{algo:diff_indicator}
\begin{algorithmic}[1]
\Require Segment index $s_{b,l}$ from $s$, segment $j$ where $0 \leq j \leq S-1$
\Ensure Differentiable indicator $\widetilde{\mathbb{I}}[s_{b,l}=j]$

\State $\operatorname{box}(x)
    \gets \operatorname{ReLU}(x)
    - \operatorname{ReLU}(x-1)$
\Comment{differentiable \emph{clamp} from $0$ to $1$}

\State $\widetilde{\mathbb{I}}[s_{b,l}=j]
    \gets
    \operatorname{box}(s_{b,l}-j+1)
    -
    \operatorname{box}(s_{b,l}-j)$
\Comment{differentiable version of $\mathbb{I}[s_{b,l}=j]$}

\State \Return $\widetilde{\mathbb{I}}[s=j]$
\end{algorithmic}
\end{algorithm}
With these two helper functions, we end up optimizing the gradients more smoothly and properly for jointly training the boundary predictor. Once the one-hot assignment between tokens and segments is complete, continuing in \autoref{algo:downsample}, we normalize the weights and finally perform downsampling with a batch-level matrix multiplication.

\section{VQA Benchmarks}
\label{sec:benchmark_details}
In this section, we introduce each of 14 VQA benchmarks we use in our experiments.

\paragraph{VQAv2.} VQAv2~\citep{vqav2} is a large scale VQA benchmark that consist more than 265K open-ended visual questions. All questions are paired with 10 ground truth answer candidates to accurately evaluate the model's predictions. Given the fact the ground truths are not publicly available, all evaluation results will need to be submitted to EvalAI for scoring.

\paragraph{SQA.} SQA, also known as ScienceQA~\citep{SQA}, is a VQA benchmark especially for science domains. Questions are organized hierarchically, covering more than 25 topics. Note that this benchmark contains multimodal questions and text-only questions: to rigorously examine visual understanding capabilities of models, we only report the aggregated accuracy results of multimodal questions.

\paragraph{MME.} The MME benchmark~\citep{MME} evaluates model performance across a total of 14 tasks targeting both perceptual and cognitive abilities. We only report the score of the \textit{perceptual split} since cognitive abilities have little to do with visual compression. MME tries to prevent data leakage for fair evaluation by manually designed instruction-answer pairs.

\paragraph{MMBench.}

MMBench~\citep{MMBench}, a bilingual (English \& Chinese) VQA multiple-choice benchmark, is rigorously curated with well-designed quality control. It also introduces a rigorous \texttt{CircularEval} strategy to ensure the model is robust to the order of choices (i.e., A, B, C, D). We report our results with a single round.

\paragraph{GQA.} The GQA~\citep{GQA} benchmark evaluates visual scene understanding and reasoning capabilities from both images and scene graphs. It also includes spatial attributes and object features paired with well-designed questions. However, we follow LLaVA-1.5~\citep{llava1.5} pipeline to exclude object-level questions during our evaluation.

\paragraph{MMMU.} MMMU~\citep{MMMU} evaluates multimodal models on hard tasks that require a wide range of knowledge and strong reasoning abilities. The benchmark consists of more than 10K questions spanning spanning six different disciplines, sourced from exams and textbooks. We only report the overall aggregated accuracy for the simplicity of comparison.

\paragraph{TextVQA.}

TextVQA~\citep{TextVQA} evaluates a MLLM's ability to
capture text embedded within images. It's the most widely used and popular OCR benchmark, which provides a list of candidates for ground truth answers to mitigate the effect of formatting issues in model's responses.

\paragraph{OCRBench.} OCRBench~\citep{OCRBench} is a comprehensive OCR evaluation benchmark. It contains almost 30 datasets spanning different forms of embedded text: multilingual text, handwritten text, non-semantic text, and mathematical expression recognition.

\paragraph{OCRBenchv2.} As an extension of OCRBench, OCRBenchv2~\citep{OCRBenchv2} presents a larger-scale bilingual text-centric benchmark and provides $4\times$ more tasks than OCRBench. Concretely, it covers more than 30 diverse scenarios with 10K human-verified question-answering pairs.

\paragraph{DocVQA.} DocVQA~\citep{DocVQA} specifically offers a testbed for document images, consisting of 50K questions within 12K document images. We use $Accuracy@NL<0.5$, which quantifies the percentage of prediction examples whose normalized edit distance is less than 0.5, as our evaluation metric reported in this paper.

\paragraph{ChartQAPro.} 

ChartQAPro\citep{ChartQAPro} is a recent benchmark that consists of over 1K chart images such as dashboards and infographics. It's characterized by almost 2K questions spanning multiple-choice, conversational, hypothetical, and unanswerable ones.

\paragraph{POPE.} POPE~\citep{POPE} evaluates object hallucination in models via curated binary questions (i.e., `yes' or `no') that asks whether something is present in the given image. Three splits of hallucinated objects are provided: \texttt{random} (a randomly selected object), \texttt{common} (a very common object in daily life), and \texttt{adversarial} (a very similar but still different object in the image). Metrics like Accuracy, Recall, Precision, and F1 Score measure hallucination levels across three sampling strategies, and we report the arithmetic average of accuracy across 3 different splits above.

\paragraph{LLaVA-in-the-wild.} LLaVA-Bench~\citep{llava}, also known as LLaVA-in-the-wild, collects a a small but diverse set of 24 images along with 60 questions. All questions expect open-ended free-response answers, thus LLM-as-a-judge is applied to evaluate model's performance.

\paragraph{MM-Vet.} MM-Vet~\citep{MM-Vet} is a similar free-response benchmark to LLaVA-Bench, but it offers a more structured family of visual questions spanning recognition, OCR, knowledge, language generation, spatial awareness, and math. LLM-as-a-judge is used to evaluate answers from models.

\section{Efficiency Analyses}
\label{sec:efficiency_details}
\begin{figure}[ht]
    \centering
    \includegraphics[width=1.0\linewidth]{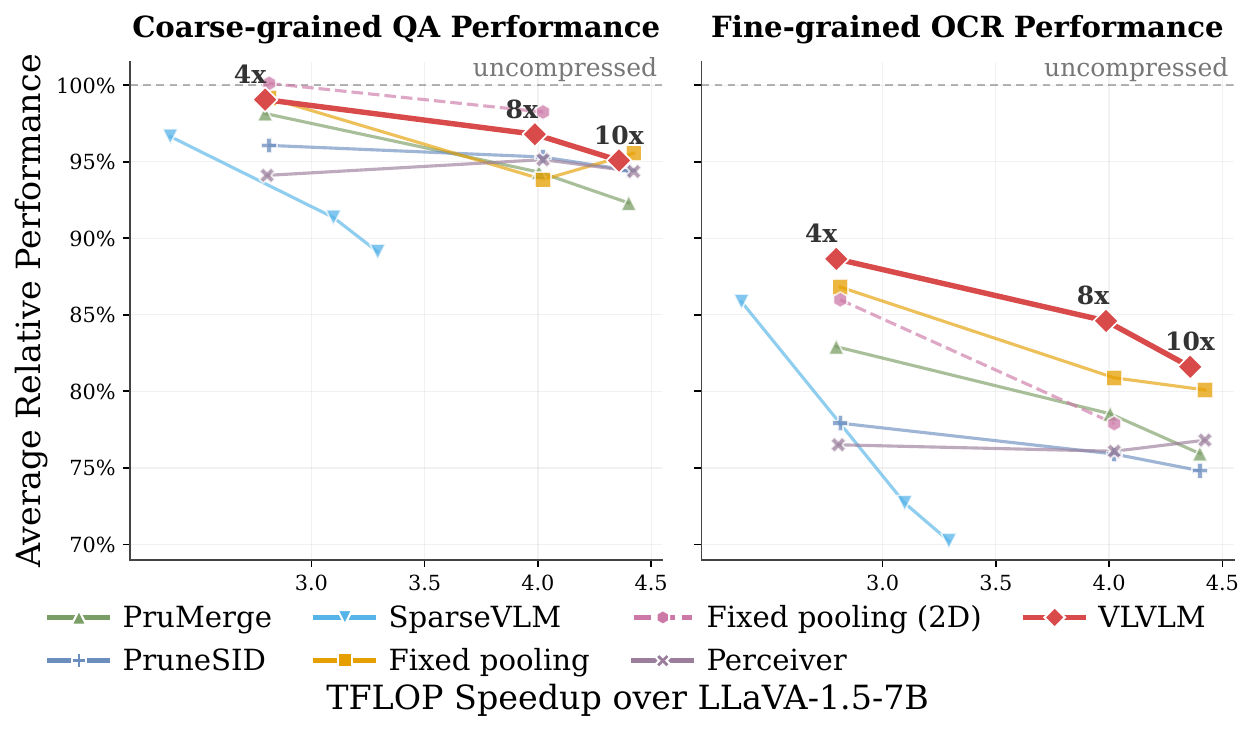}
    
    \caption{\methodname delivers the most favorable compute-performance tradeoff compared to baselines.}        
    \label{fig:tradeoff_full}
\end{figure}

In this section, we conduct detailed efficiency analysis of our proposed \methodname, spanning tradeoff between FLOPs and performance, reduced memory usage (KV cache and GPU peak memory), LLM prefill latency across model architectures (LLaVA and Qwen3VL) and input resolutions (resized and native).
\paragraph{FLOP-Accuracy Tradeoff.} In \autoref{fig:tradeoff_full}, we examine the tradeoff between relative improvements in TFLOPs and relative retention in task performance. The x-axis reports the relative TFLOP speedup with respect to the original LLaVA-1.5-7B, while the y-axis indicates the relative performance to LLaVA-1.5-7B, aggregated over benchmarks. 
\methodname reaches the most favorable FLOP-accuracy tradeoff for fine-grained OCR-heavy performance, and remains competitive for coarse-grained QA performance against strong baselines.

\begin{figure}[ht]
    \centering
    
    \includegraphics[width=1.0\linewidth]{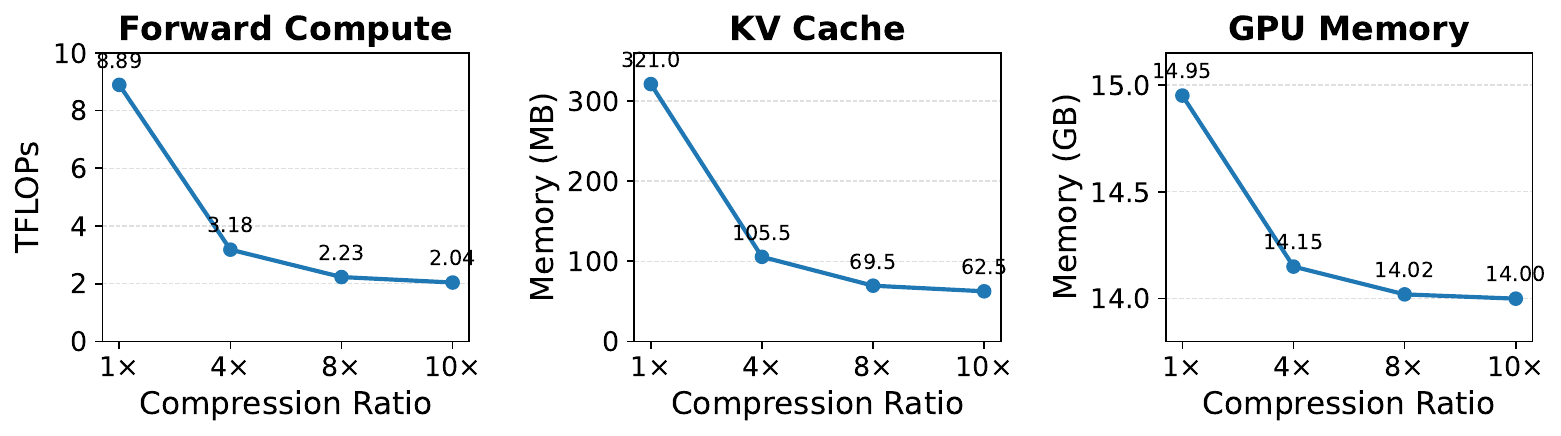}
    
    \caption{Both KV cache and GPU memory are reduced as compression becomes more aggressive.}
    
    \label{fig:memory_metrics}
\end{figure}

\paragraph{Reduced memory usage.} we report memory metrics such as KV cache and allocated memory across different compression budgets in \autoref{fig:memory_metrics}. We find that when the number of image tokens is reduced, not only the TFLOP drops, but also the KV cache (e.g., 68\% reduction in KV cache under 4$\times$ compression) and allocated memory (i.e., VRAM consumption) are less consumed due to the much reduced sequence length.
Additionally, as shown in \autoref{tab:official_llava_others}, boundary predictor leads to only a negligible increase in TFLOPs compared with using fixed pooling. In \autoref{tab:overhead}, we also report the number of parameters to assess the overhead in terms of memory. For LLaVA 1.5 model the boundary predictor adds only 4.2M, 0.06\% to the total number of parameters.

\begin{table}[ht]
    \centering
    \caption{Boundary Predictor Overhead.}
    \adjustbox{width=0.7\linewidth}{
    \begin{tabular}{cc}
        \toprule
        \textbf{Module} & \textbf{\#Params} \\
        \midrule
        Vicuna-1.5-7B & 6.61B(95.26\%) \\
        ViT-L/14 & 303.51M(4.37\%) \\
        MLP projector & 20.98M(0.30\%) \\        \rowcolor{green!10}Boundary predictor & 4.20M(\textbf{0.06\%}) \\
        \bottomrule
    \end{tabular}}    
    \label{tab:overhead}
\end{table}

\paragraph{Prefill Latency improvement on LLaVA.} In \autoref{tab:llava_latency}, we measure the prefill latency (LLM prefill latency and end-to-end (E2E) prefill latency) to demonstrate the efficiency gain beyond FLOPs, spanning a diverse collection of benchmarks (TextVQA, DocVQA for OCR-heavy tasks, MME, GQA, POPE, AND MM-Vet or general VQA tasks). Under $4\times$ compression, most methods and baselines including \methodname can reach up to $2\times$ prefill latency speedup with a single batch size; SparseVLM only reaches up to $1.5\times$ latency boost since it starts merging image tokens during the LLM layer.

\begin{table}[ht]
    \centering
    \caption{Prefill latency improvement on multiple benchmarks for LLaVA 1.5 7B model. Numbers are in milliseconds on average across all benchmark samples.}
    \adjustbox{width=1.0\linewidth}{
    \begin{tabular}{cccccc}
    \toprule
    \thead{\textbf{Method}} & \thead{\textbf{MME}\\(ms)} &  \thead{\textbf{TextVQA}\\(ms)} & \thead{\textbf{DocVQA}\\(ms)} & \thead{\textbf{GQA}\\(ms)} & \thead{\textbf{POPE}\\(ms)} \\
    \midrule
    \multicolumn{2}{c}{\textit{\textbf{LLM prefill latency}}} \\
    LLaVA-1.5 7B & 60.02 & 65.79 & 57.37 & 59.31 & 55.59 \\
    \rowcolor{gray!10}\multicolumn{6}{c}{4x compression} \\ 
    PruMerge & 29.82 & 32.12 & 29.17 & 29.37 & 29.42 \\
    PruneSID & 28.96 & 32.37 & 29.07 & 29.19 & 29.20 \\
    SparseVLM & 42.44 & 46.34 & 41.03 & 41.65 & 42.75 \\
    Fixed pooling & 29.81 & 33.34 & 29.93 & 30.03 & 30.03 \\
    \textbf{\methodname} & 29.62 & 33.34 & 30.00 & 30.23 & 29.78 \\
    \midrule
    \multicolumn{2}{c}{\textit{\textbf{E2E prefill latency}}} \\
    LLaVA-1.5 7B & 61.05 & 66.89 & 58.37 & 60.32 & 56.57 \\
    \rowcolor{gray!10}\multicolumn{6}{c}{4x compression} \\ 
    PruMerge & 28.45 & 32.59 & 29.55 & 29.76 & 29.81 \\
    PruneSID & 29.35 & 32.84 & 29.46 & 29.58 & 29.58 \\
    SparseVLM & 42.90 & 46.86 & 41.47 & 42.09 & 43.19  \\
    Fixed pooling & 30.20 & 33.82 & 30.33 & 30.43 & 30.42 \\
    \textbf{\methodname} & 30.02 & 33.82 & 30.40 & 30.63 & 30.17 \\

    \bottomrule
    \end{tabular}}
    \label{tab:llava_latency}
\end{table}

    

\paragraph{Prefill latency improvement on Qwen3VL.} In validate the latency gains with more modern VLMs, in \autoref{tab:latency}, we further measure the prefill latency improvement on multiple benchmarks including OCRBench, TextVQA, and ChartQAPro for Qwen3VL 4B model. We first conduct profiling experiment on single-sample (batch size = 1) setting, and \methodname achieves similar prefill speedup as other baselines such as fixed pooling and PruneSID. To maximize GPU utilization, we also consider batched (batch size = 4) setting for inference, which is not supported by PruneSID. \methodname accelerates both LLM prefill latency and E2E prefill latency similar to fixed pooling does, while PruneSID introduces excessive latency overhead for E2E prefill latency.

\begin{table}[ht]
    \centering
    \caption{Prefill latency improvement on multiple benchmarks for Qwen3VL 4B model. Numbers are in milliseconds on average across all benchmark samples.}
    \adjustbox{width=1.0\linewidth}{
    \begin{tabular}{ccccccc}
    \toprule
    \thead{\textbf{Method}} & \thead{\textbf{OCRBench}\\(ms)} & \thead{\textbf{TextVQA}\\(ms)} & \thead{\textbf{ChartQAPro}\\(ms)} & \thead{\textbf{OCRBench}\\(ms)} & \thead{\textbf{TextVQA}\\(ms)} & \thead{\textbf{ChartQAPro}\\(ms)} \\
    & \multicolumn{3}{c}{batch size = \textbf{1}} & \multicolumn{3}{c}{batch size = \textbf{4}} \\
    \midrule
    \multicolumn{2}{c}{\textit{\textbf{LLM prefill latency}}} \\

    Qwen3VL-4B & 92.02 & 69.50 & 131.79 & 406.78 & 299.09 & 830.45 \\
    \rowcolor{gray!10}\multicolumn{7}{c}{4x compression} \\ 
    PruneSID & 57.77 & 53.54 & 63.62 & \multicolumn{3}{c}{batch inference not supported} \\
    Fixed pooling & 57.76 & 53.87 & 63.49 & 123.85 & 147.11 & 216.54 \\
    \textbf{\methodname} & 58.45 & 54.00 & 63.02 & 124.36 & 143.52 & 215.41 \\
    \midrule
    \multicolumn{2}{c}
    {\textit{\textbf{E2E prefill latency}}} \\
    Qwen3VL-4B & 180.80 & 104.41 & 266.48 & 723.91 & 443.73 & 1346.26 \\
    \rowcolor{gray!10}\multicolumn{7}{c}{4x compression} \\ 
    PruneSID & \textcolor{red}{181.39} & \textcolor{red}{113.39} & 261.53 & \multicolumn{3}{c}{batch inference not supported} \\
    Fixed pooling & 147.68 & 91.00 & 199.58 & 448.59 & 302.27 & 738.30 \\
    \textbf{\methodname} & 152.76 & 93.27 & 200.17 & 459.05 & 305.95 & 745.08 \\

    \bottomrule
    \end{tabular}}
    \label{tab:latency}
\end{table}



\begin{table}[ht]
    \centering
    
    \caption{Compatibility with Flash-attention allows for much faster training.}
    
    \adjustbox{width=0.7\linewidth}{
    \begin{tabular}{cc}
        \toprule
        \textbf{\thead{Attention}} & \textbf{\thead{pretraining time}} \\
        \midrule
        w/o Flash-attention & 55 hours \\
        \cellcolor{green!10}w Flash-attention &  \cellcolor{green!10}\textbf{30 hours} \textcolor{red}{(1.8$\times$)} \\
        \bottomrule
    \end{tabular}}
    
    \label{tab:flash_attn}
\end{table}

\paragraph{Compatibility with Flash-attention.} Many existing training-free methods such as PruMerge~\citep{prumerge}, iLLaVA~\citep{hu2026illavaimageworthfewer}, and Hawk~\citep{zhu2026hawkheadimportanceawarevisual} rely on heuristics from attention patterns, making them inflexible and incompatible with efficient attention implementations like Flash-attention~\citep{flashattention}. Flash-attention provides an IO-aware attention algorithm to reduce the number of memory reads/writes within GPUs. Another advantage of \methodname is that it is fully independent of the specific implementation of attention and hence Flash-attention can be seamlessly integrated into our training and inference pipeline. \autoref{tab:flash_attn} shows that during the token alignment/pretraining stage of LLaVA, the training efficiency can be largely improved, reaching 1.8$\times$ speedup. Our compatibility with Flash-attention allows for much faster training, which otherwise would be impossible if our method were relying on attention heuristics.

\section{Coarse-grained Benchmark Results}
\label{sec:coarse_grained}

\paragraph{Detailed results on coarse-grained benchmarks for LLaVA-based experiments.} For coarse-grained benchmarks including general QA (VQAv2~\citep{vqav2}, SQA~\citep{SQA}, MME~\citep{MME}, MMBench~\citep{MMBench}), reasoning (GQA~\citep{GQA}, MMMU~\citep{MMMU}), hallucination detection (POPE~\citep{POPE}), and free-response QA (LLaVA-B~\citep{llava}, MM-Vet~\citep{MM-Vet}), we report detailed benchmark-level results for our experiments on LLaVA, SigLIP2, and Qwen2.5 in \autoref{tab:official_llava_others}, \autoref{tab:official_siglip_others}, \autoref{tab:official_qwen_others}, respectively. We observe that overall, \methodname preserves up to 99\% performance of the original uncompressed model under moderate compression (4$\times$), and maintains 95\% performance under more aggressive compression (8$\times$ and 10$\times$).

\begin{table*}[ht]
    \centering
    \caption{Detailed results on LLaVA 1.5 7B on other coarser-grained benchmarks. The {\setlength{\fboxsep}{1pt}\colorbox{green!10}{best}} and \underline{second best} results are highlighted among {\setlength{\fboxsep}{1pt}\colorbox{cyan!10}{training-free}} methods and {\setlength{\fboxsep}{1pt}\colorbox{orange!10}{training-based}} methods where $*$ indicates statistically significant improvements against fixed pooling.}
        \adjustbox{width=0.9\textwidth}{
    \begin{tabular}{cccccccccccc}
        \toprule
        \textbf{\thead{Model}} & 
        \textbf{\thead{VQAv2}} & \textbf{\thead{SQA}} & \textbf{\thead{MME}} & \textbf{\thead{MMBench}} & \textbf{\thead{GQA}} & \textbf{\thead{MMMU}} & \textbf{\thead{POPE}} & \textbf{\thead{LLaVA-B}} & 
        \textbf{\thead{MM-Vet}} & \textbf{\thead{Avg. Ret.}} &
        \textbf{\thead{TFLOPs}} \\
        \midrule
        \rowcolor{gray!20}\multicolumn{12}{c}{upper bound (keep 576/576 tokens out of the image encoder)} \\
        LLaVA-1.5-7B & 76.75 & 68.42 & 1425.34 & 74.43 & 58.34 & 34.9 & 85.18 & 57.4 & 29.0 & 100\% & 8.89 \\
        \midrule
        \rowcolor{gray!20}\multicolumn{12}{c}{$4\times$ compression (keep 144/576 tokens out of image encoder)} \\
        \cellcolor{cyan!10}PruMerge & \underline{74.01} & 68.07 & \cellcolor{green!10}\textbf{1408.83} & \underline{73.66} & 55.04 & \underline{34.6} & 81.36 & 61.7 & 27.0 & 98.14\% & 3.18(2.8$\times$) \\
        \cellcolor{cyan!10} PruneSID & 73.44 & 67.33 & 1290.23 & 72.74 & 54.86 & 33.1 & 79.92 & 59.9 & 27.6 & 96.06\% & 3.16(2.8$\times$) \\

        \cellcolor{cyan!10}SparseVLM & 72.79 & \underline{68.67} & 1350.62 & \cellcolor{green!10}\textbf{73.98} & 54.25 & 33.7 & 80.80 & 56.1 & 28.5 & 96.64\% & 3.74(2.3$\times$) \\
        \cellcolor{orange!10}Perceiver & 71.05 & 67.97 & 1306.41 & 71.56 & 52.50 & 33.2 & 81.50 & 60.5 & 23.5 & 94.10\% & 3.17(2.8$\times$) \\
        
        \cellcolor{orange!10}fixed pooling & \cellcolor{green!10}\textbf{74.06} & 67.82 & 1335.40 & 71.72 & \underline{55.67} & 34.3 & \underline{83.75} & \underline{64.1} & \underline{29.9} & \underline{99.16\%} & 3.16(2.8$\times$) \\

        \cellcolor{orange!10}fixed (2D) & 73.93 & 67.28 & 1333.49 & 72.15 & \cellcolor{green!10}\textbf{56.52} & 32.6 & \cellcolor{green!10}\textbf{84.19} & \cellcolor{green!10}\textbf{68.6} & \cellcolor{green!10}\textbf{31.1} & \cellcolor{green!10}\textbf{100.11\%} & 3.16(2.8$\times$) \\        
        \cellcolor{orange!10}\textbf{\methodname} & 73.93 & \cellcolor{green!10}\textbf{68.72} & \underline{1363.67}\textsuperscript{*} & 73.27\textsuperscript{*} & 55.38 & \cellcolor{green!10}\textbf{35.6} & 83.28 & 60.6 & \underline{29.1} & 99.05\% & 3.18(2.8$\times$) \\

        \midrule
        \rowcolor{gray!20}\multicolumn{12}{c}{$8\times$ compression (keep 72/576 tokens out of the image encoder)} \\
        \cellcolor{cyan!10}PruMerge & 70.67 & 68.07 & 1311.21 & 72.33 & 52.01 & \cellcolor{green!10}\textbf{34.3} & 77.53 & 58.8 & 25.3 & 94.31\% & 2.22(4.0$\times$) \\
        \cellcolor{cyan!10}PruneSID & \underline{72.37} & 68.67 & 1280.62 & \cellcolor{green!10}\textbf{73.02} & \underline{54.10} & 33.8 & 79.33 & 57.6 & \underline{26.7} & 95.30\% & 2.21(4.0$\times$) \\
        \cellcolor{cyan!10}SparseVLM & 68.19 & 67.43 & 1248.54 & 70.80 & 51.14 & 34.0 & 76.53 & 50.2 & 26.0 & 91.35\% & 2.87(3.1$\times$) \\
        \cellcolor{orange!10}Perceiver & 70.64 & \underline{69.21} & \cellcolor{green!10}\textbf{1379.20} & \underline{72.52} & 52.61 & 33.4 & 79.69 & \underline{61.0} & 24.1 & 95.13\% & 2.21(4.0$\times$) \\
        \cellcolor{orange!10}fixed pooling & 72.13 & 69.11 & 1280.78 & 71.65 & 53.78 & \underline{34.0} & 82.15 & 50.7 & 25.8 & 93.82\% & 2.21(4.0$\times$) \\
        \cellcolor{orange!10}fixed (2D) & \cellcolor{green!10}\textbf{72.48} & 67.67 & 1312.89 & 71.17 & \cellcolor{green!10}\textbf{55.65} & 33.1 & \cellcolor{green!10}\textbf{83.46} & \cellcolor{green!10}\textbf{61.8} & \cellcolor{green!10}\textbf{31.1} & \cellcolor{green!10}\textbf{98.24\%} & 2.21(4.0$\times$)\\
        \cellcolor{orange!10}\textbf{\methodname} & 72.11 & \cellcolor{green!10}\textbf{69.36} & \underline{1352.07}\textsuperscript{*} & 71.35 & 53.66 & 33.9 & \underline{83.16}\textsuperscript{*} & 60.0 & \underline{27.2} & \underline{96.79\%} & 2.23(4.0$\times$) \\
        \midrule
        \rowcolor{gray!20}\multicolumn{12}{c}{$10\times$ compression (keep 58/576 tokens out of the image encoder)} \\
        \cellcolor{cyan!10}PruMerge & 69.15 & 68.17 & 1258.86 & 71.40 & 50.90 & 33.6 & 76.40 & 52.5 & \underline{26.7} & 92.30\% & 2.02(4.4$\times$) \\
        \cellcolor{cyan!10}PruneSID & \cellcolor{green!10}\textbf{71.67} & 68.67 & 1297.33 & \cellcolor{green!10}\textbf{73.13} & \cellcolor{green!10}\textbf{53.17} & 33.9 & 78.76 & 55.8 & 25.8 & 94.43\% & 2.02(4.4$\times$) \\

        \cellcolor{cyan!10}SparseVLM & 66.55 & 68.27 & 1214.72 & 69.66 & 50.57 & \cellcolor{green!10}\textbf{34.7} & 74.28 & 45.7 & 24.3 & 89.11\% & 2.70(3.3$\times$) \\
        
        \cellcolor{orange!10}Perceiver & 70.70 & \underline{68.77} & \underline{1325.25} & 71.33 & 52.36 & 33.6 & 79.63 & \cellcolor{green!10}\textbf{59.6} & 24.5 & 94.36\% & 2.01(4.4$\times$) \\
        
        \cellcolor{orange!10}fixed pooling & \underline{71.49} & 68.02 & \cellcolor{green!10}\textbf{1359.05} & \underline{72.17} & \underline{53.02} & 34.3 & \cellcolor{green!10}\textbf{82.14} & \underline{57.1} & 26.1 & \cellcolor{green!10}\textbf{95.54\%} & 2.01(4.4$\times$) \\
        
        \cellcolor{orange!10}\textbf{\methodname} & 70.86 & \cellcolor{green!10}\textbf{69.46} & 1309.44 & 70.80 & 52.76 & \underline{34.4} & \underline{81.97} & 55.2 & \cellcolor{green!10}\textbf{27.1} & \underline{95.07\%} & 2.04(4.4$\times$) \\
         \bottomrule
    \end{tabular}}
        \label{tab:official_llava_others}
\end{table*}

\begin{table*}[ht]
    \centering
    \caption{Detailed results on LLaVA 1.5 7B with SigLIP2 image encoder on other coarser-grained benchmarks. The {\setlength{\fboxsep}{1pt}\colorbox{green!10}{best}} and \underline{second best} results are highlighted among {\setlength{\fboxsep}{1pt}\colorbox{orange!10}{training-based}} methods where $*$ indicates statistically significant improvements against fixed pooling.}
        \adjustbox{width=0.9\textwidth}{
    \begin{tabular}{cccccccccccc}
        \toprule
        \textbf{\thead{Model}} & 
        \textbf{\thead{VQAv2}} & \textbf{\thead{SQA}} & \textbf{\thead{MME}} & \textbf{\thead{MMBench}} & \textbf{\thead{GQA}} & \textbf{\thead{MMMU}} & \textbf{\thead{POPE}} & \textbf{\thead{LLaVA-B}} & 
        \textbf{\thead{MM-Vet}} & \textbf{\thead{Avg. Ret.}} &
        \textbf{\thead{TFLOPs}} \\
        \midrule
        \rowcolor{gray!20}\multicolumn{12}{c}{upper bound (keep 576/576 tokens out of the image encoder)} \\
        
        ViT-L-16-siglip2-384 & 79.41 & 71.05 & 1514.87 & 76.65 & 60.38 & 34.9 & 87.44  & 65.5 & 29.1 & 100\% & 8.89 \\        
        \midrule
        \rowcolor{gray!20}\multicolumn{12}{c}{$4\times$ compression (keep 144/576 tokens out of image encoder)} \\
        \cellcolor{orange!10}Perceiver & 74.58 & \cellcolor{green!10}\textbf{72.14} & \underline{1384.61} & 75.03 & 54.42 & 33.7 & 83.46 & 58.4 & 28.1 & 94.73\% & 3.16(2.8$\times$) \\
        \cellcolor{orange!10}fixed pooling & \cellcolor{green!10}\textbf{77.28} & 68.91 & \cellcolor{green!10}\textbf{1418.32} & \underline{75.51} & \underline{58.06} & \cellcolor{green!10}\textbf{35.3} & \textbf{86.39} & \textbf{63.2} & \cellcolor{green!10}\textbf{28.3} & \cellcolor{green!10}\textbf{97.36\%} & 3.16(2.8$\times$) \\
        \cellcolor{orange!10}\textbf{\methodname} & \underline{76.82} & \underline{69.01} & 1381.33 & \cellcolor{green!10}\textbf{75.71} & \cellcolor{green!10}\textbf{58.67} & \underline{34.4} & \cellcolor{green!10}\textbf{86.39} & \cellcolor{green!10}\textbf{63.2} & \underline{28.0} & \underline{96.78\%} & 3.18(2.8$\times$) \\        
        \midrule        \rowcolor{gray!20}\multicolumn{12}{c}{$8\times$ compression (keep 72/576 tokens out of the image encoder)} \\
        \cellcolor{orange!10}Perceiver & 73.82 & \cellcolor{green!10}\textbf{71.94} & \cellcolor{green!10}\textbf{1384.35} & \cellcolor{green!10}\textbf{74.69} & 53.51 & \underline{34.3} & 81.31 & \underline{62.3} & \underline{27.8} & 94.84\% & 2.21(4.0$\times$) \\
        \cellcolor{orange!10}fixed pooling & \cellcolor{green!10}\textbf{75.43} & 68.22 & 1309.92 & \underline{74.27} & \cellcolor{green!10}{\textbf{56.44}} & \cellcolor{green!10}\textbf{35.1} & \cellcolor{green!10}\textbf{85.36} & 61.6 & 27.7 & \underline{95.03\%} & 2.21(4.0$\times$) \\
        \cellcolor{orange!10}\textbf{\methodname} & \underline{73.96} & \underline{69.26} & \underline{1340.40*} & 73.73 & \underline{55.18} & 34.2 & \underline{83.10} & \cellcolor{green!10}\textbf{64.1} & \cellcolor{green!10}\textbf{30.2} & \cellcolor{green!10}\textbf{95.70\%} & 2.23(4.0$\times$) \\        
        \midrule \rowcolor{gray!20}\multicolumn{12}{c}{$10\times$ compression (keep 58/576 tokens out of the image encoder)} \\
        \cellcolor{orange!10}Perceiver & 73.51 & \cellcolor{green!10}\textbf{71.74} & 1343.66 & \cellcolor{green!10}\textbf{75.19} & 53.57 & \underline{34.6} & 82.50 & \cellcolor{green!10}\textbf{64.0} & 27.2 & \underline{94.85\%} & 2.01(4.4$\times$) \\
        \cellcolor{orange!10}fixed pooling & \underline{74.96} & 69.41 & \underline{1361.73} & \underline{74.27} & \cellcolor{green!10}\textbf{56.29} & 33.3 & \cellcolor{green!10}\textbf{84.63} & 61.7 & \underline{27.6} & 94.81\% & 2.01(4.4$\times$) \\ \cellcolor{orange!10}\textbf{\methodname} & \cellcolor{green!10}\textbf{74.98} & \underline{69.86} & \cellcolor{green!10}\textbf{1376.57} & 73.25 & \underline{55.54} & \cellcolor{green!10}\textbf{36.3*} & \underline{84.19} & \underline{61.9} & \cellcolor{green!10}\textbf{28.4} & \cellcolor{green!10}\textbf{95.95\%} & 2.04(4.4$\times$) \\
        \bottomrule        
    \end{tabular}}
        \label{tab:official_siglip_others}
\end{table*}

\begin{table*}[ht]
    \centering
    
    \caption{Detailed results on LLaVA 1.5 with Qwen2.5-14B LLM on other coarser-grained benchmarks. The {\setlength{\fboxsep}{1pt}\colorbox{green!10}{best}} and \underline{second best} results are highlighted among {\setlength{\fboxsep}{1pt}\colorbox{cyan!10}{training-free}} methods and {\setlength{\fboxsep}{1pt}\colorbox{orange!10}{training-based}} methods where $*$ indicates statistically significant improvements against fixed pooling.}
    
    \adjustbox{width=0.9\linewidth}{
    \begin{tabular}{cccccccccccc}
        \toprule
        \textbf{\thead{Model}} & 
        \textbf{\thead{VQAv2}} & \textbf{\thead{SQA}} & \textbf{\thead{MME}} & \textbf{\thead{MMBench}} & \textbf{\thead{GQA}} & \textbf{\thead{MMMU}} & \textbf{\thead{POPE}} & \textbf{\thead{LLaVA-B}} & 
        \textbf{\thead{MM-Vet}} &  \textbf{\thead{Avg. Ret.}} &
        \textbf{\thead{TFLOPs}} \\
        \midrule
        \rowcolor{gray!20}\multicolumn{12}{c}{upper bound (keep 576/576 tokens out of the image encoder)} \\
        LLaVA Qwen2.5-14B & 77.63 & 76.00 & 1573.12 & 79.19 & 58.92 & 47.6 & 85.16 & 70.2 & 30.7 & 100\% & 17.71 \\
        \midrule
        \rowcolor{gray!20}\multicolumn{12}{c}{$4\times$ compression (keep 144/576 tokens out of image encoder)} \\
        \cellcolor{cyan!10}PruMerge & 74.06 & 75.31 & 1490.82 & 77.93 & 54.60 & 46.4 & 81.79 & 66.5 & 26.0 & 94.80\% & 5.62(3.2$\times$) \\
        \cellcolor{cyan!10} PruneSID & 74.29 & 74.32 & 1487.53 & 78.00 & 54.86 & 47.0 &  83.20 & \underline{68.7} & 26.1 & 95.44\% & 5.60(3.2$\times$) \\ \cellcolor{orange!10}Perceiver & 70.72 & \underline{75.56} & 1482.94 & 77.31 & 52.70 & 47.8 & 82.45 & 61.7 & 23.1 & 92.47\% & 5.60(3.2$\times$) \\
        \cellcolor{orange!10}fixed pooling & \cellcolor{green!10}\textbf{75.06} & 74.17 & \cellcolor{green!10}\textbf{1510.43} & \underline{78.16} & \underline{55.75} & \underline{48.3} & \underline{83.96} & 66.4 & \underline{27.2} & \underline{96.31\%} & 5.60(3.2$\times$) \\
        \cellcolor{orange!10}\textbf{\methodname} & \underline{74.90} & \cellcolor{green!10}\textbf{76.35} & \underline{1497.72} & \cellcolor{green!10}\textbf{78.98} & \cellcolor{green!10}\textbf{56.12} & \cellcolor{green!10}\textbf{49.3} & \cellcolor{green!10}\textbf{84.34} & \cellcolor{green!10}\textbf{69.3} & \cellcolor{green!10}\textbf{31.1} & \cellcolor{green!10}\textbf{98.86\%} & 5.63(3.2$\times$) \\
        \midrule
        \rowcolor{gray!20}\multicolumn{12}{c}{$8\times$ compression (keep 72/576 tokens out of the image encoder)} \\
        \cellcolor{cyan!10}PruMerge & 70.89 & 75.21 & 1388.75 & 77.02 & 52.59 & 46.9 & 78.73 & 65.5 & 23.9 & 91.91\% & 3.61(4.9$\times$) \\
        \cellcolor{cyan!10} PruneSID & \cellcolor{green!10}\textbf{73.00} & 74.76 & \underline{1434.29} & \underline{77.66} & \cellcolor{green!10}\textbf{54.38} & \cellcolor{green!10}\textbf{47.9} & 83.24 & \underline{66.3} & \underline{25.0} & \underline{94.24\%} & 3.58(4.9$\times$) \\
        \cellcolor{orange!10}Perceiver & 68.87 & \cellcolor{green!10}\textbf{77.59} & 1399.61 & 76.31 & 52.20 & 47.4 & 80.25 & 61.8 & 21.7 & 90.81\% & 3.58(4.9$\times$) \\
        \cellcolor{orange!10}fixed pooling & 72.71 & 75.16 & 1422.09 & 77.15 & \underline{54.01} & \underline{47.6} & \underline{83.59} & 64.5 & 24.5 & 93.54\% & 3.58(4.9$\times$) \\
        \cellcolor{orange!10}\textbf{\methodname} & \underline{72.86} & \underline{76.25} & \cellcolor{green!10}\textbf{1440.47} & \cellcolor{green!10}\textbf{77.79} & 53.97 & 46.9 & \cellcolor{green!10}\textbf{83.79} & \cellcolor{green!10}\textbf{67.4} & \cellcolor{green!10}\textbf{27.5} & \cellcolor{green!10}\textbf{95.34\%} & 3.61(4.9$\times$) \\
        \midrule
        \rowcolor{gray!20}\multicolumn{12}{c}{$10\times$ compression (keep 58/576 tokens out of the image encoder)} \\  \cellcolor{cyan!10}PruMerge & 69.38 & 75.21 & 1352.54 & 76.42 & 51.53 & 46.9 & 77.34 & 64.6 & \underline{24.5} & 91.04\% & 3.18(5.5$\times$) \\
        \cellcolor{cyan!10} PruneSID & \cellcolor{green!10}\textbf{72.25} & 74.62 & \underline{1441.86} & \cellcolor{green!10}\textbf{77.11} & \underline{53.67} & \cellcolor{green!10}\textbf{48.0} & 82.88 & \cellcolor{green!10}\textbf{67.3} & \textbf{24.9} & \underline{94.05\%} & 3.16(5.5$\times$) \\
        \cellcolor{orange!10}Perceiver & 55.56 & 73.67 & 1092.56 & 56.71 & 45.36 & 45.8 & 74.95 & 28.1 & 14.9 & 73.26\% & 3.16(5.5$\times$) \\
        \cellcolor{orange!10}fixed pooling & \underline{72.04} & \underline{75.31} & 1427.13 & \underline{76.47} & \cellcolor{green!10}\textbf{54.27} & \underline{47.6} & \cellcolor{green!10}\textbf{83.95} & 65.6 & 23.1 & 93.17\% & 3.16(5.5$\times$) \\
        \cellcolor{orange!10}\textbf{\methodname} & 71.26 & \cellcolor{green!10}\textbf{75.61} & \cellcolor{green!10}\textbf{1488.41} & 75.37 & 53.63 & 46.7 & \underline{83.86} & \underline{66.4} & \cellcolor{green!10}\textbf{27.0} & \cellcolor{green!10}\textbf{94.57\%} & 3.22(5.5$\times$) \\
         \bottomrule
    \end{tabular}}
        \label{tab:official_qwen_others}
\end{table*}

\paragraph{Coarse-grained benchmark results for Qwen3VL.} In \autoref{tab:Qwenvl_others}, we evaluate our Qwen3VL experiment on coarse-grained general VQA tasks, covering benchmarks such as MMBench, MME, GQA, and POPE. We observe that on these simple benchmarks, all methods including \methodname and representative baselines are perform well, revealing applicability on modern state-of-the-art VLMs. Besides, it is worth noting that our Qwen3VL experiment is a continued finetuning experiment, not training the model from scratch, which is the way our VLVLM is originally designed. We also believe that if we could train Qwen3VL from scratch with our method, it would lead to even less performance degradation.

\begin{table}[ht]
    \centering
    \caption{Qwen3VL Performance on coarse-grained VQA benchmarks. Our method and baselines all maintain good performance on tasks where fine-grained perception is rarely needed.}
    \adjustbox{width=1.0\linewidth}{
    \begin{tabular}{ccccc}
    \toprule
    \thead{\textbf{Method}} & \thead{\textbf{MMBench}} & \thead{\textbf{MME}} & \thead{\textbf{GQA}} & \thead{\textbf{POPE}} \\
    \midrule
    Qwen3VL-4B & 83.90 & 1710.48 & 62.49 & 89.66 \\
    + SFT@66K & 88.42 & 1729.54 & 62.94 & 90.22 \\

    \rowcolor{gray!10}\multicolumn{5}{c}{Additional 4x compression} \\ 
    \cellcolor{cyan!10}PruneSID & 85.63 & 1638.41 & 61.13 & 89.35 \\
    \cellcolor{orange!10}Fixed pooling@66K & 85.31 & 1668.44 & 60.41 & 88.90 \\
    \cellcolor{orange!10}\textbf{\methodname}@66K & 84.97 & 1680.89 & 59.54 & 89.22 \\

    \bottomrule
    \end{tabular}}
    \label{tab:Qwenvl_others}
\end{table}

\section{Detailed Boundary Analyses}
\label{sec:additional_boundary_eval}

\begin{figure}[ht]
    \centering
    \includegraphics[width=1.0\linewidth]{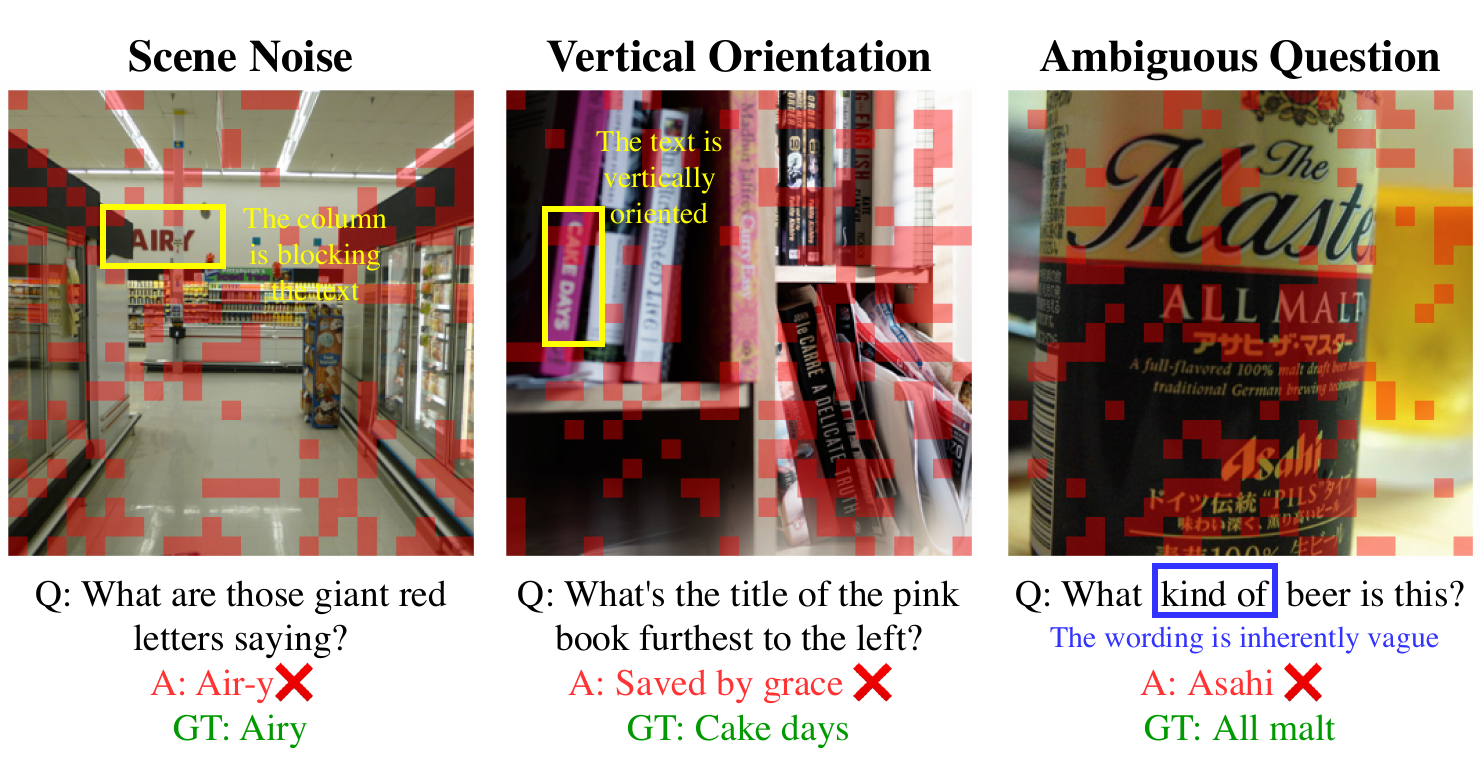}
    
    \caption{Failure mode analysis. \methodname is still sensitive to scene noise, vertical oriented text, and ambiguous/vague questions.}
    \label{fig:failure_mode}
    
\end{figure}
\paragraph{Failure Mode Analysis.} 
we identify three failure modes of \methodname for OCR-related questions: scene noise; vertical orientation; ambiguous question. \autoref{fig:failure_mode} shows that if the scene contains apparent noise around the text region being asked for (e.g., the column is blocking the text), the model's answer may also include such noise and lead to incorrect answer (e.g., ``Air-y'' instead of ``Airy''). Secondly, when the text is positioned vertically rather than horizontally (e.g., the phrase ``Cake days'' is vertically oriented), due to 1D downsampling, model may not be able to keep track of textual context. Lastly, if the wording of the question itself is ambiguous (e.g., the query of ``What \emph{kind of} beer'' can be interpreted as either the category or the brand of the beer), the model may produce unintended answer. 
To address these issues, future work may explore 2-dimensional ways of downsampling the image tokens~\citep{gong2026cubistmergespatialpreservingtokenmerging}, as well as principled ways of adaptive compression conditioned on prompts~\citep{visiontrim, sparsevlm}.

\begin{figure}[ht]
    \centering
    \includegraphics[width=1.0\linewidth]{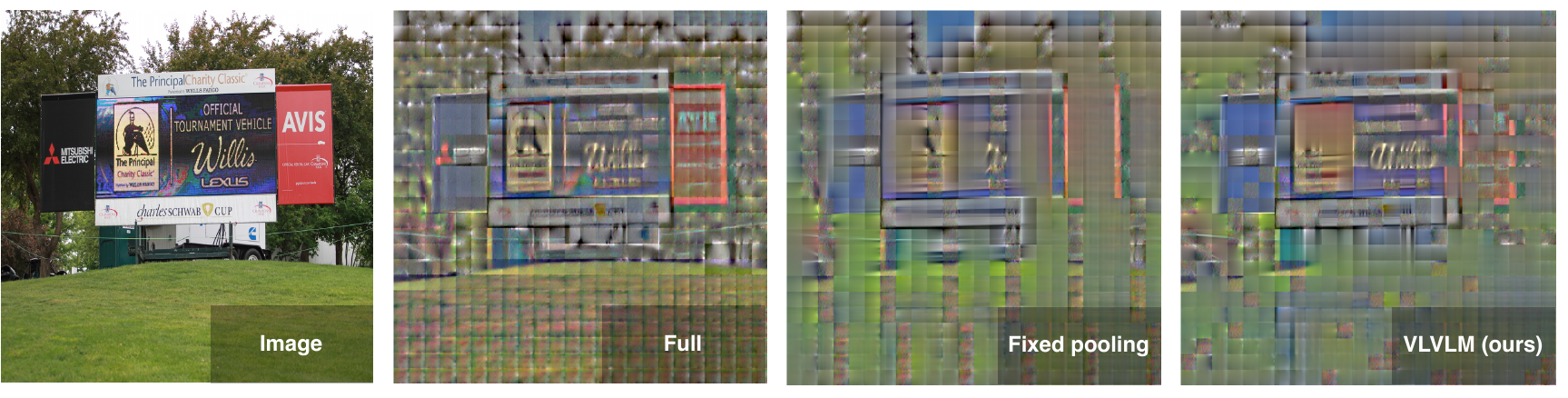}
    
    \caption{\methodname reconstructs the fine-grained regions better than fixed pooling.}
    
    \label{fig:recon}
\end{figure}
\paragraph{Reconstruction-oriented boundary evaluation.} We also evaluate the predicted boundaries under a different hypothesis: if the boundaries are better under \methodname, the critical regions within an image should be reconstructed better via an  MAE~\citep{he2021maskedautoencodersscalablevision} model\footnote{ We use the MAE of H (i.e., huge) size since it has the same patch size (i.e., 14) as CLIP image encoders used in our experiments to avoid resolution mismatch.} when other image patches are being masked. \autoref{fig:recon} shows that under 25\% compression ratio, even though fixed pooling and \methodname reach similar reconstruction loss globally (1.212 vs. 1.207), our method is able to reconstruct the \emph{critical parts of the image} better, namely the display board with much denser information than the grass below.

\begin{figure}[ht]
    \centering
    \includegraphics[width=1.0\linewidth]{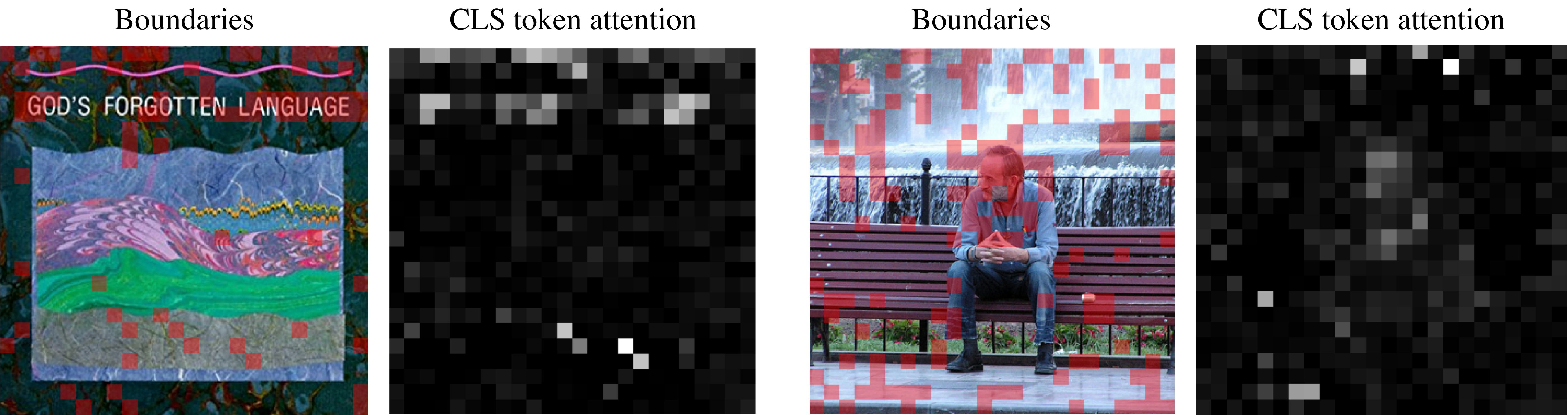}
    
    \caption{Qualitative validation against CLS token attention maps. Our selected boundaries largely encompass the image tokens that obtain the highest \texttt{CLS}-token attention.}
    
    \label{fig:CLS}
\end{figure}

\paragraph{CLS token-based boundary evaluation.} To further assess the effectiveness of \methodname, we compare our predicted boundaries against the attention maps of the \texttt{CLS} token. The attention received by the \texttt{CLS} token, commonly used as a simple proxy for token importance~\citep{EViT}, indicates which image tokens encode the most salient semantics of an image. Using the \texttt{CLS} token attention averaged across all heads, \autoref{fig:CLS} shows that our selected boundaries largely encompass the image tokens that obtain the highest \texttt{CLS}-token attention.

\begin{figure*}[ht]
    \centering
    \includegraphics[width=0.9\linewidth]{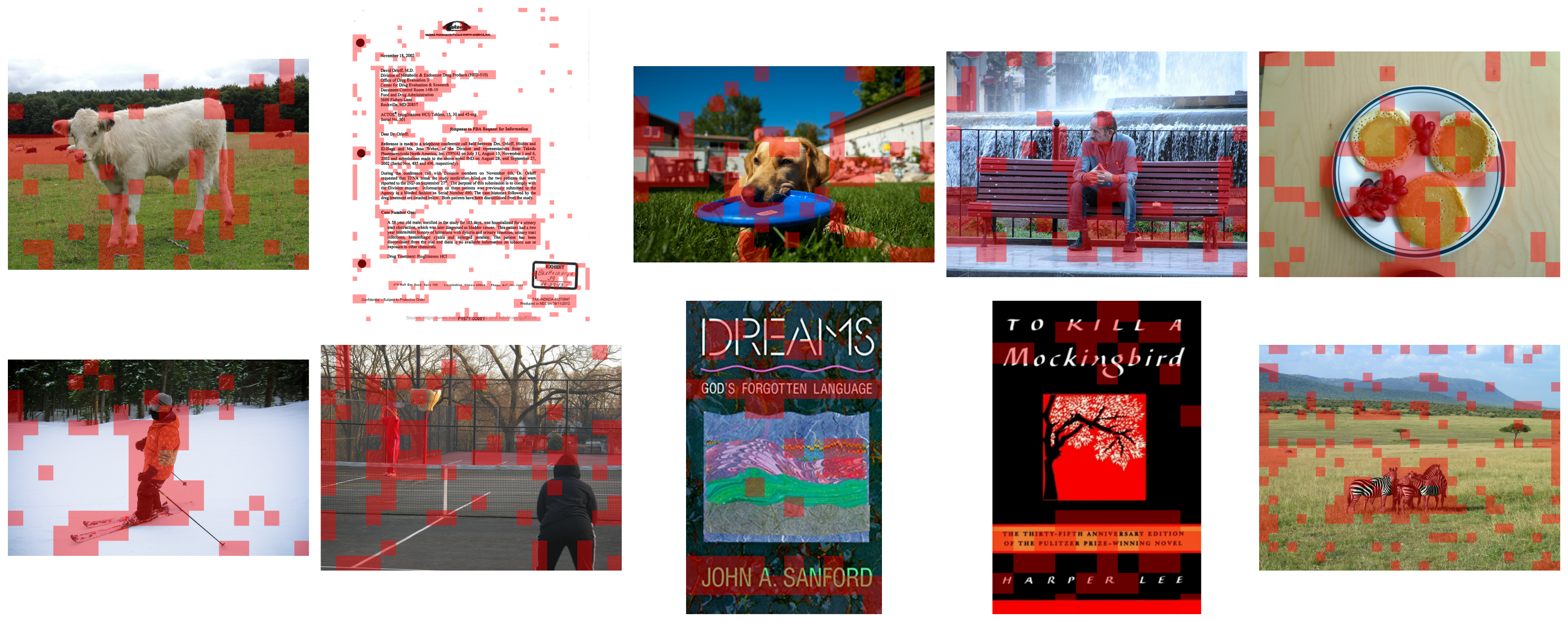}
    \caption{Qwen3VL transferred boundaries on images with different scene complexity, resolution, orientation, and aspect ratio.}
    \label{fig:qwen3vl_boundaries}
\end{figure*}

\begin{figure*}[ht]
    \centering
    \includegraphics[width=0.9\linewidth]{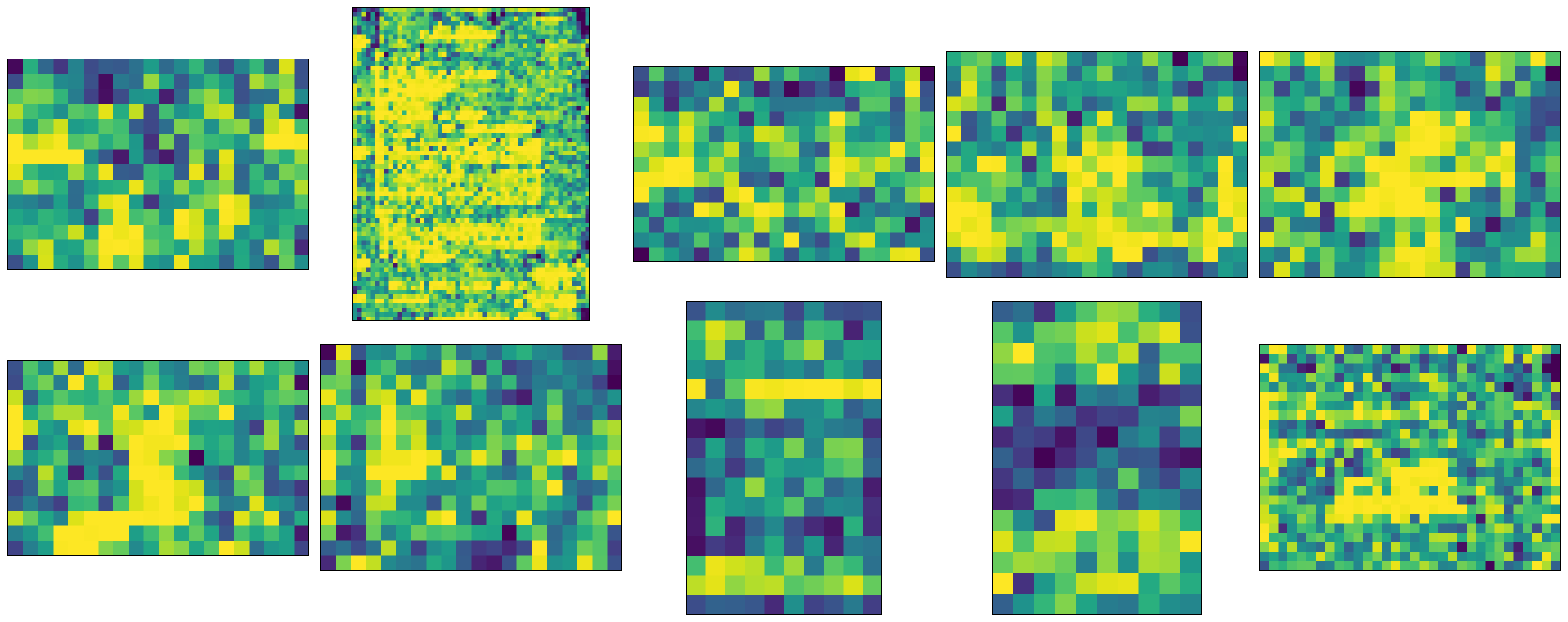}
    \caption{The underlying boundary probabilities corresponding to \autoref{fig:qwen3vl_boundaries}.}
    \label{fig:qwen3vl_boundary_probs}
\end{figure*}

\paragraph{Qwen3VL transferred boundaries.} Since Qwen3VL, unlike LLaVA, preserves the original resolution and aspect ratio of any given image, we further present boundary examples for the Qwen3VL model, spanning a variety of images in terms of content complexity, resolution, orientation, and aspect ratio, shown in \autoref{fig:qwen3vl_boundaries}. We demonstrate the selected boundaries using the learned boundary predictor transferred from our SigLIP2 experiments. We observe from \autoref{fig:qwen3vl_boundaries} that boundaries are robustly aligned with important regions of the images, and \autoref{fig:qwen3vl_boundary_probs} reveals the underlying boundary probabilities in which image tokens will be selected.

\section{Prompt-Aware Variant of \methodname} 
\label{sec:vlvlm_plus}
\paragraph{Key Design.} Recent works have also investigated leveraging the text prompt to adaptively guide the image compression process \citep{sparsevlm,visiontrim,CDPruner,cai2025flashvlmtextguidedvisualtoken}. Here, we argue that it is very simple to modify our current \methodname during inference time to make it \textit{prompt-aware}. We propose a simple yet effective variant of our method \methodname called \methodname++, which adjusts the original boundary map according to visual-text relevance. Formally,
we denote the image sequence length $N$, prompt token length $M$, and the CLIP embedding space $C$. Given the image embeddings $\mathbf{I} \in \mathbb{R}^{N \times C}$ and  text embeddings $\mathbf{T} \in \mathbb{R}^{M \times C}$, we compute the image-text relevance scores $R$ in a similar fashion to \citet{CDPruner}:
\begin{equation}
    \mathbf{R} =
    \operatorname{MeanPool}
    \left(\mathbf{I}\mathbf{T}^{\top}\right)
    \in \mathbb{R}^{N}.
\end{equation}
We can adjust the original boundary map $\mathbf{B} \in \mathbb{R}^{N}$ as follows:
\begin{equation}
    \mathbf{B}' =
    \alpha \mathbf{R} +
    (1-\alpha)\mathbf{B},
\end{equation}
where $\alpha \in [0,1]$ controls the contribution
of the prompt-aware relevance scores. 

\begin{table}[ht]
    \centering
    
    \caption{Results of the prompt-aware variant of \methodname.}
    \label{tab:VLVLM_plus_plus}
    \adjustbox{width=1.0\linewidth}{
    \begin{tabular}{ccccccccc}
        \toprule
        \textbf{\thead{Model}} & \textbf{\thead{TextVQA}} & \textbf{\thead{OCRBench}} & \textbf{\thead{OCRBenchv2}} & \textbf{\thead{DocVQA}} & \textbf{\thead{ChartQAPro}} & \textbf{\thead{Avg. Ret.}} \\
        \midrule
        \rowcolor{gray!20}\multicolumn{9}{c}{upper bound (keep 576/576 tokens out of the image encoder)} \\
        LLaVA-1.5-7B & 58.16 & 18.5 & 23.8 & 25.61 & 12.04 & 100\% \\
        \rowcolor{gray!20}\multicolumn{7}{c}{$4\times$ compression (keep 144/576 tokens out of image encoder)} \\
        \cellcolor{orange!10}\textbf{\methodname} & 55.84 & \textbf{16.5} & 20.9 & 20.39 &10.91 & 88.65\%  \\
        \hdashline
        \cellcolor{orange!10}\textbf{\methodname++} ($\alpha=0.25$) & \underline{56.02} & \underline{15.9} & 20.7 & 20.35 & \textbf{11.46} & 88.78\% \\
        \cellcolor{orange!10}\textbf{\methodname++} ($\alpha=0.5$) & 55.77 & 16.2 & 20.7 & \underline{20.43} & 11.27 & 88.76\% \\
        \cellcolor{orange!10}\textbf{\methodname++} ($\alpha=0.75$) & \textbf{56.25} & \underline{16.4} & \textbf{21.0} & \textbf{21.36} & \textbf{11.46} & \cellcolor{green!10}\textbf{90.44\%}  \\ 
        \bottomrule
    \end{tabular}}
\end{table}

\begin{figure}[ht]
    \centering
    \includegraphics[width=1.0\linewidth]{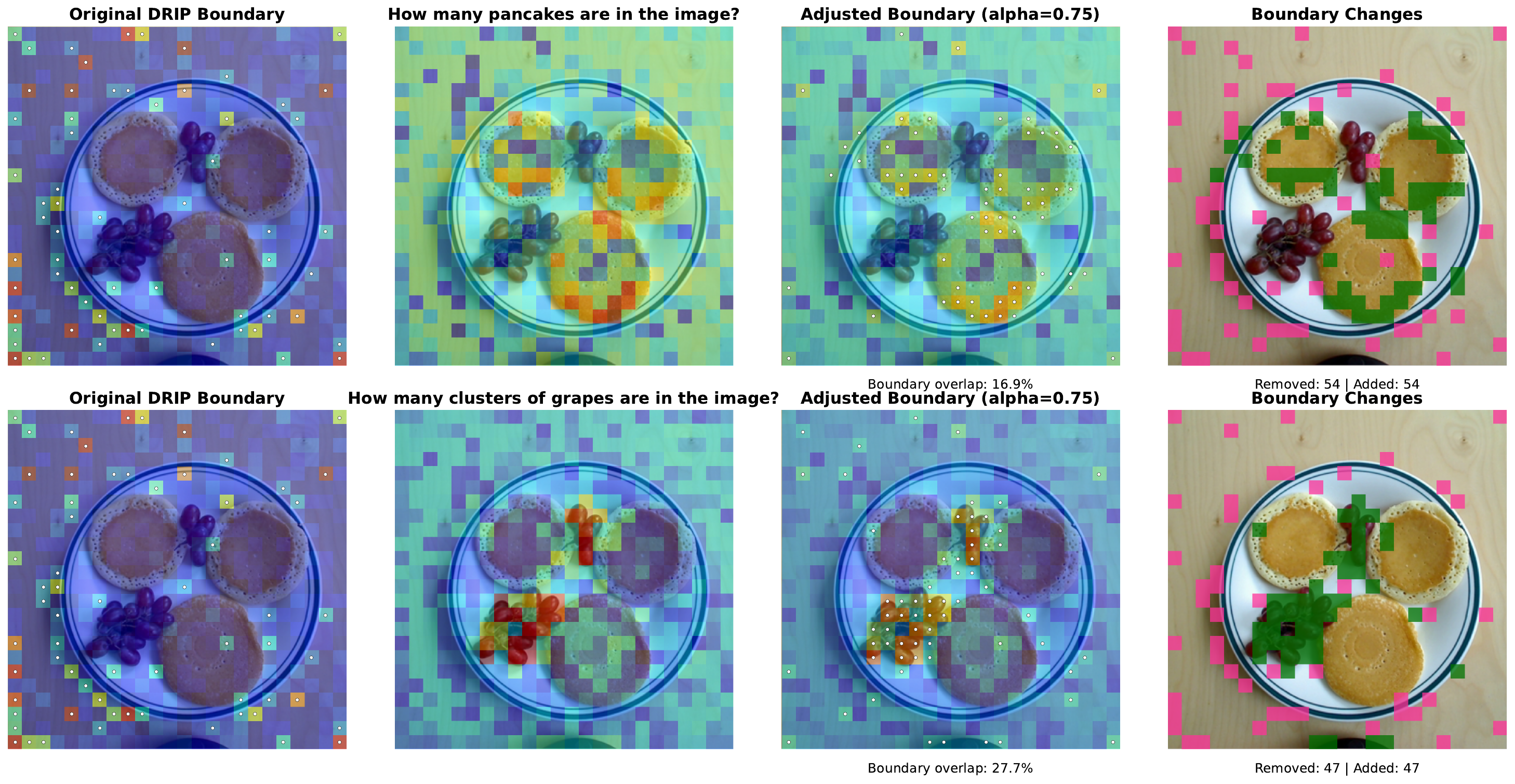}
    \caption{How \methodname++ can adapt the boundaries based on the given prompt.}
    \label{fig:prompt_aware_boundary}
\end{figure}

\paragraph{Results.} In \autoref{tab:VLVLM_plus_plus}, we find that $\alpha=0.75$ gives the best performance and \methodname++ can further improve performance of \methodname up to 2\% (from 88\% to 90\%) on average under the same inference budget. Moreover, in \autoref{fig:prompt_aware_boundary}, we also demonstrate a pair of visual examples, in which the original boundaries are adjusted based on the prompt. Specifically, when the prompt mentions pancakes, we observe that many tokens around pancakes are newly added (\textcolor{Green}{green} tokens) and lots of background tokens are discarded (\textcolor{magenta!90!black}{pink} tokens). Conversely, when the prompt talks about grapes, the tokens around grapes are discovered (\textcolor{Green}{green} tokens) whereas some background tokens are dropped (\textcolor{magenta!90!black}{pink} tokens). This observation reliably validates that our prompt-aware design actually leads to boundaries adaptive to the prompt, bringing even better performance.

\section{Additional Result Analyses}
\label{sec:more_results}
\begin{figure}[ht]
    \centering
    
    \includegraphics[width=1.0\linewidth]{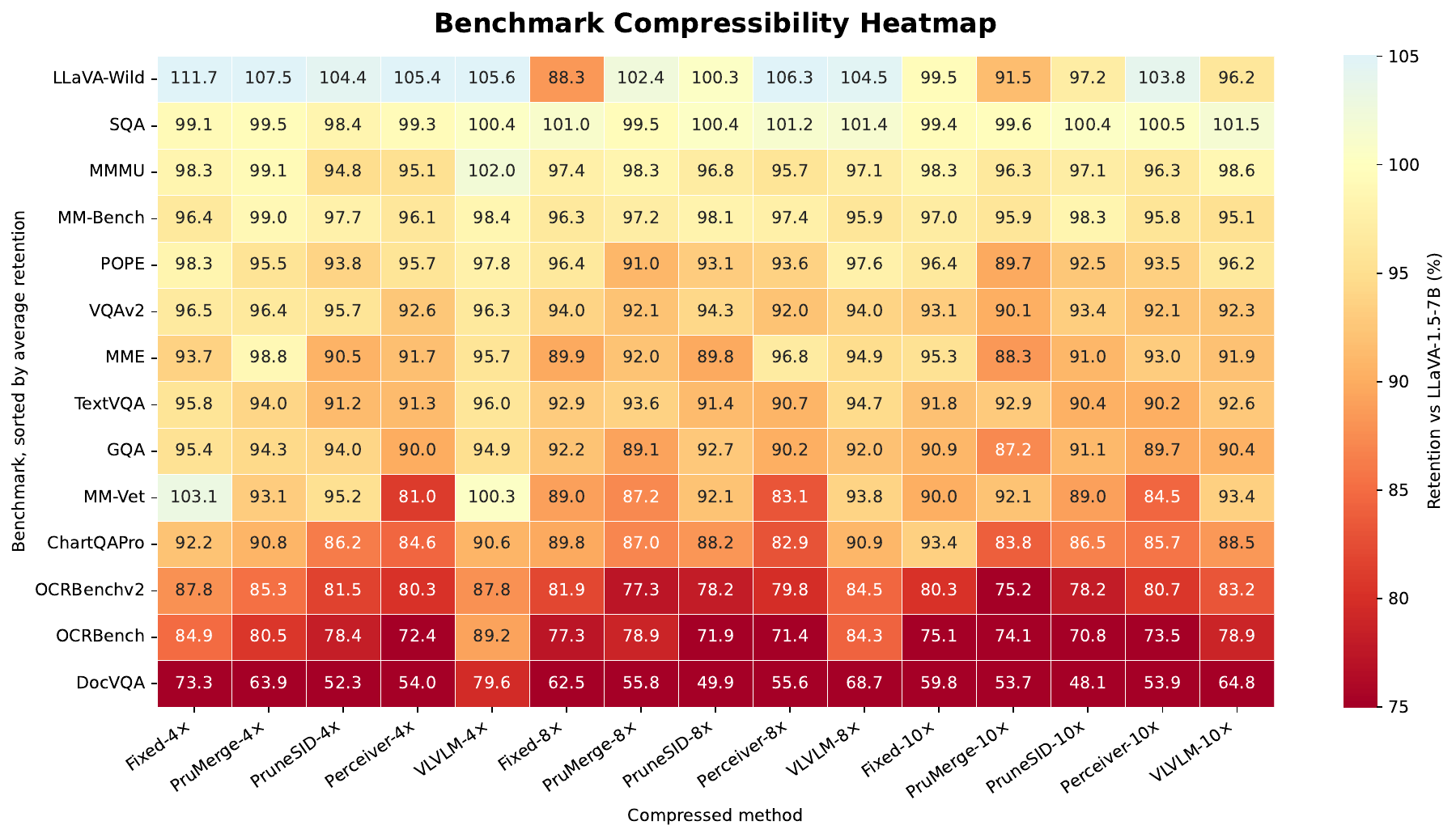}
    
    \caption{Benchmark Compressibility Heatmap.}
     \label{fig:compressibility}
\end{figure}

\paragraph{Benchmark Compressibility.} We further study the \textbf{\textit{compressibility}} of each VQA benchmark by examining their relative performance under token compression. \autoref{fig:compressibility} presents all 14 VQA benchmarks ranked by performance retention. We observe that benchmarks such as LLaVA-in-the-wild, SQA, MMMU, and MM-Bench are highly compressible, suggesting that they primarily depend on a global understanding of the visual input. In contrast, most OCR-centric benchmarks (DocVQA, OCRBench, OCRBenchv2, and ChartQAPro), which need fine-grained recognition, are highly vulnerable and sensitive to token compression. The only exception is TextVQA benchmark, which only moderately degrades with higher compression. This can be explained by the fact that the training and validation splits of TextVQA already appears in LLaVA training data corpus; therefore, its in-distribution nature makes the performance degrade less.

\begin{figure}[ht]
    \centering
    \includegraphics[width=1.0\linewidth]{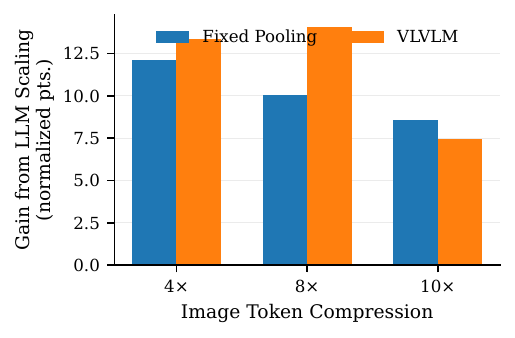}
    \caption{Effect of LLM Scaling. 
    }
    \label{fig:llm_scaling}
\end{figure}

\paragraph{Effect of LLM Scaling.} Since we have scaled from Vicuna 7B LLM model to Qwen 2.5 14B, it would be interesting to measure the according performance gain of our proposed method and compare it with baselines such as fixed pooling. We exclusively analyze the performance gain on OCR benchmarks. \autoref{fig:llm_scaling} presents the amount of OCR performance improvement after LLM scaling. It first illustrates that a larger and better LLM (i.e., Qwen 2.5 14B) can bring significant performance gain for both fixed pooling and \methodname. More importantly, under 4$\times$ and 8 $\times$ compression, \methodname even obtain larger scaling benefits than fixed pooling.

\section{Training Dynamics}
\label{sec:training_dynamics}
\paragraph{theoretical minimum boundary loss.} To derive the theoretical lower bound of the boundary loss, we consider a binomial random variable $K\sim \mathrm{Binomial}(L,\phi)$, where $L$ is the sequence length and $\phi$ is the compression ratio. Our boundary loss can then be written as
\begin{equation}
\mathcal{L}_{boundary}
=
-\frac{1}{L}\log P(K=k).  
\end{equation}
This loss is minimized when $k=L\cdot\phi$. Hence, the theoretical minimum of the boundary loss, which is nonzero, is given by
\begin{equation}
\mathcal{L}_{min}
=
-\frac{1}{L}
\log P(K=L\cdot\phi).   
\end{equation}

\begin{figure}[ht]
    \centering
    \includegraphics[width=1.0\linewidth]{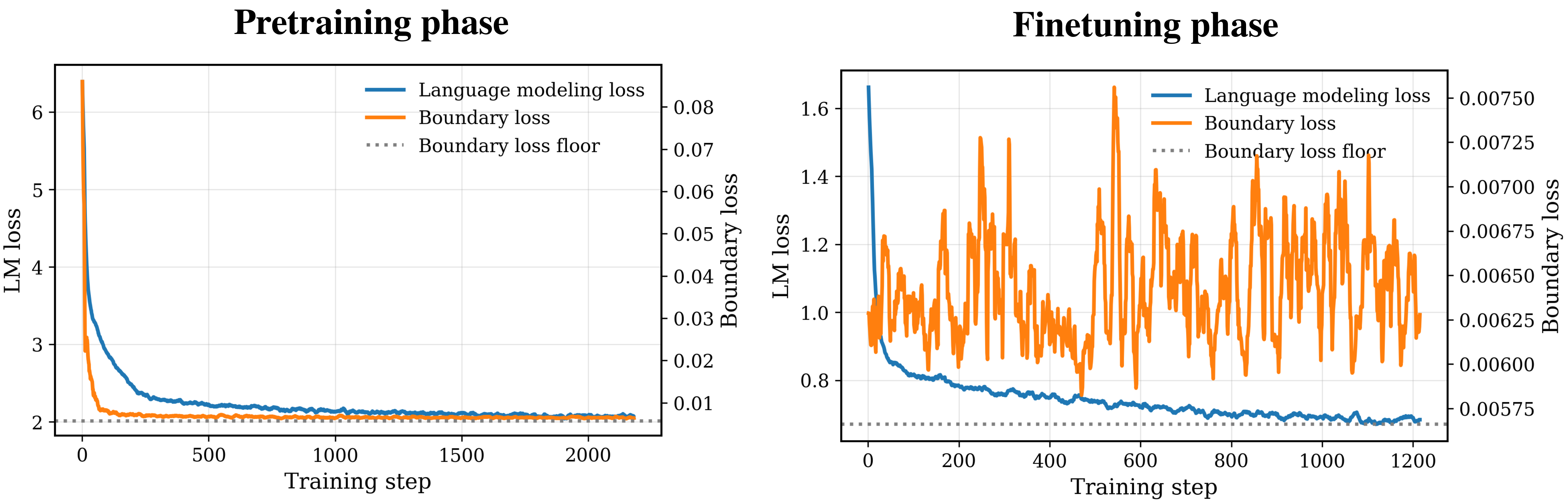}    
    \caption{The loss curve for both LM loss and boundary loss in the pretraining phase (left) and finetuning phase (right).}   
    \label{fig:curve}
\end{figure}

\paragraph{Training Loss Curves.} We additionally present the training loss curves for both the token alignment/pretraining phase and the instruction finetuning phase, as shown in \autoref{fig:curve}. We assume a \texttt{4x} compression setting and also plot this theoretical bound for the boundary loss. Concretely, at the beginning of pretraining, both the LM loss and the boundary loss are very large because the boundary predictor is randomly initialized and does not yet enforce the target compression ratio. Both losses then drop rapidly, with the boundary loss converging particularly fast. During instruction finetuning, the LM loss starts relatively high (above 1.6) and decreases gradually over training steps, while the boundary loss, which is already very small after pretraining, fluctuates around the theoretical minimum. It does not exactly attain this minimum because boundary positions are continually sampled during training.

\begin{table*}[ht]
    \centering
    \caption{An motivating example to show that training can significantly recover performance. We report our results under $4\times$ compression and find a significant performance gap between training-free fixed pooling and trained fixed pooling methods.}

    \adjustbox{width=1.0\textwidth}{
    \begin{tabular}{cccccccccccccccc}
        \toprule
        \thead{\textbf{VQA Benchmark}} & \multicolumn{4}{c}{\textbf{\thead{General}}} & \multicolumn{2}{c}{\textbf{\thead{Reasoning}}} & \multicolumn{5}{c}{\textbf{\thead{{OCR}}}} & \textbf{\thead{Hallu}} & \multicolumn{2}{c}{\textbf{\thead{Free-response}}} \\
        \cmidrule(lr){2-5} \cmidrule(lr){6-7} \cmidrule(lr){8-12} \cmidrule(lr){13-13} \cmidrule(lr){14-15}
        Model & \rotatebox{90}{VQAv2} & \rotatebox{90}{SQA} & \rotatebox{90}{MME} & \rotatebox{90}{MM-Bench} & \rotatebox{90}{GQA} & \rotatebox{90}{MMMU} & \rotatebox{90}{{TextVQA}} & \rotatebox{90}{OCRBench} & \rotatebox{90}{OCRBenchv2} & \rotatebox{90}{DocVQA} & \rotatebox{90}{ChartQAPro} & \rotatebox{90}{POPE} & \rotatebox{90}{LLaVA-Wild} & \rotatebox{90}{MM-Vet} & \rotatebox{90}{\texttt{TFLOPs}} \\
        \midrule
        \rowcolor{gray!20}\multicolumn{16}{c}{upper bound (keep 576/576 tokens out of the image encoder)} \\
        LLaVA-1.5-7B & 76.75 & 68.42 & 1425.34 & 74.43 & 58.34 & 34.9 & 58.16 & 18.5 & 23.8 & 25.61 & 12.04 & 85.18 & 57.4 & 29.0 & 8.89 \\
        \midrule
        \rowcolor{gray!20}\multicolumn{16}{c}{$4\times$ compression (keep 144/576 tokens out of image encoder)} \\
        PruMerge & 74.01 & 68.07 & \textbf{1408.83} & \textbf{73.66} & 55.04 & \textbf{34.6} & 54.69 & 14.9 & 20.3 & 16.37 & 10.93 & 81.36 & 61.7 & 27.0 & 3.18 \\        
        \makecell{fixed pooling\\(no train)} & 68.34 & 68.07 & 1272.47 & 69.04 & 52.93 & 33.8 & 49.94 & 9.0 & 16.4 & 10.51 & 10.29 & 80.35 & 46.2 & 23.0 & 3.16 \\
        \makecell{fixed pooling\\(trained)} & \textbf{74.06} & 67.82 & 1335.40 & 71.72 & \textbf{55.67} & 34.3 & \textbf{55.74} & \textbf{15.7} & \textbf{20.9} & \textbf{18.78} & \textbf{11.10} & \textbf{83.75} & \textbf{64.1} & \textbf{29.9} & 3.16 \\
        \bottomrule        
    \end{tabular}}
    \label{tab:motivation}
\end{table*}

\begin{table*}[ht]
    \centering
    \caption{Raw evaluation results of compression-budget generalization for the discussion "You Only Train it Once".}
    \adjustbox{width=1.0\textwidth}{
    \begin{tabular}{cccccccccccccccc}
        \toprule
        \thead{\textbf{VQA Benchmark}} & \multicolumn{4}{c}{\textbf{\thead{General}}} & \multicolumn{2}{c}{\textbf{\thead{Reasoning}}} & \multicolumn{5}{c}{\textbf{\thead{{OCR}}}} & \textbf{\thead{Hallu}} & \multicolumn{2}{c}{\textbf{\thead{Free-response}}} \\
        \cmidrule(lr){2-5} \cmidrule(lr){6-7} \cmidrule(lr){8-12} \cmidrule(lr){13-13} \cmidrule(lr){14-15}
        Model & \rotatebox{90}{VQAv2} & \rotatebox{90}{SQA} & \rotatebox{90}{MME} & \rotatebox{90}{MM-Bench} & \rotatebox{90}{GQA} & \rotatebox{90}{MMMU} & \rotatebox{90}{{TextVQA}} & \rotatebox{90}{OCRBench} & \rotatebox{90}{OCRBenchv2} & \rotatebox{90}{DocVQA} & \rotatebox{90}{ChartQAPro} & \rotatebox{90}{POPE} & \rotatebox{90}{LLaVA-Wild} & \rotatebox{90}{MM-Vet} & \rotatebox{90}{\texttt{TFLOPs}} \\
        \midrule
        \rowcolor{gray!20}\multicolumn{16}{c}{upper bound (keep 576/576 tokens out of the image encoder)} \\
        LLaVA-1.5-7B & 76.75 & 68.42 & 1425.34 & 74.43 & 58.34 & 34.9 & 58.16 & 18.5 & 23.8 & 25.61 & 12.04 & 85.18 & 57.4 & 29.0 & 8.89 \\
        \midrule
        \rowcolor{gray!20}\multicolumn{16}{c}{$4\times$ compression (keep 144/576 tokens out of image encoder)} \\
        \cellcolor{orange!10}\methodname ($4\times$ - $4\times$) & 73.93 & 68.72 & 1363.67 & 73.27 & 55.38 & 35.6 & 55.84 & 16.5 & 20.9 & 20.39 & 10.91 & 83.28 & 60.6 & 29.1 & 3.18 \\        \cellcolor{purple!10}\methodname ($8\times$ - $4\times$) & 73.51 & 68.82 & 1357.76 & 72.42 & 54.56 & 32.9 & 55.64 & 16.8 & 20.6 & 20.09 & 10.72 & 83.49 & 61.0 & 28.3 & 3.18 \\        \cellcolor{purple!10}\methodname ($10\times$ - $4\times$) & 73.26 & 69.06 & 1284.65 & 71.81 & 53.47 & 33.1 & 55.05 & 16.5 & 20.6 & 20.04 & 11.19 & 83.24 & 60.6 & 26.7 & 3.18 \\
        \midrule
        \rowcolor{gray!20}\multicolumn{16}{c}{$8\times$ compression (keep 72/576 tokens out of the image encoder)} \\
        \cellcolor{orange!10}\methodname ($8\times$ - $8\times$) & 72.11 & 69.36 & 1352.07 & 71.35 & 53.66 & 33.9 & 55.05 & 15.6 & 20.1 & 17.59 & 10.94 & 83.16 & 60.0 & 27.2 & 2.23 \\       \cellcolor{purple!10}\methodname ($4\times$ - $8\times$) & 71.38 & 67.82 & 1329.75 & 72.58 & 53.86 & 34.0 & 53.39 & 14.4 & 19.2 & 17.04 & 10.71 & 81.18 & 61.3 & 27.4 & 2.23 \\        \cellcolor{purple!10}\methodname ($10\times$ - $8\times$) & 71.68 & 69.41 & 1278.54 & 71.05 & 52.91 & 33.2 & 54.33 & 15.5 & 20.3 & 17.44 & 10.80 & 82.69 & 56.5 & 25.3 & 2.23 \\
        \midrule
        \rowcolor{gray!20}\multicolumn{16}{c}{$10\times$ compression (keep 58/576 tokens out of the image encoder)} \\
        \cellcolor{orange!10}\methodname  ($10\times$ - $10\times$) & 70.86 & 69.46 & 1309.44 & 70.80 & 52.76 & 34.4 & 53.87 & 14.6 & 19.8 & 16.60 & 10.65 & 81.97 & 55.2 & 27.1 & 2.04\\
        \cellcolor{purple!10}\methodname ($4\times$ - $10\times$) & 69.95 & 68.32 & 1320.05 & 71.94 & 53.37 & 34.4 & 52.44 & 12.8 & 18.6 & 16.75 & 10.74 & 80.02 & 50.6 & 27.8 & 2.04 \\         \cellcolor{purple!10}\methodname ($8\times$ - $10\times$) & 71.40 &  69.51 & 1329.91 & 71.17 & 53.33 & 34.0 & 54.70 & 15.0 & 19.8 & 16.63 & 10.68 & 82.79 & 59.7 &  26.2 & 2.04 \\
        \bottomrule        
    \end{tabular}}
    \label{tab:generalization}
\end{table*}

\section{Limitations} 
\label{sec:limitations}
Due to the high cost of full-parameter finetuning and academic compute constraint, our experiments are limited up to 14B language model. Nevertheless, we provide evidence from \autoref{fig:llm_scaling} that 14B model, compared to 7B, consistently brings stronger model performance. Due to the limited availability of existing supervised finetuning data, along with compute constraint, we do not train our models beyond the 665K LLaVA SFT dataset. However, our discussion in the main text indeed shows the our method has the potential of obtaining better performance with more quality SFT data.

\end{document}